\documentclass[10pt,twocolumn,letterpaper]{article}

\usepackage[pagenumbers]{cvpr} 

\usepackage{blindtext}
\usepackage{lipsum}
\usepackage{duckuments}
\usepackage{multicol}
\usepackage{multirow}
\usepackage{pifont}
\usepackage{dsfont}

\newcommand{\TODO}[1]{\textbf{\color{red}[TODO: #1]}}
\renewcommand{\TODO}[1]{}

\newcommand{\ours}{ReMemSplat}

\newcommand{\paragrapht}[1]{\noindent\textbf{#1}}

\definecolor{cvprblue}{rgb}{0.21,0.49,0.74}
\usepackage[pagebackref,breaklinks,colorlinks,allcolors=cvprblue]{hyperref}

\def\confName{CVPR}
\def\confYear{2027}

\title{Feed-Forward Long Sequence Streaming 3D Gaussian Splatting\\ with Token Memory Retrieval}

\author{
  Honggyu An$^\textrm{1,*}$ \quad
  Mungyeom Kim$^\textrm{1,*}$ \quad
  Minkyeong Jeon$^\textrm{1}$ \quad
  Jisang Han$^\textrm{1}$\\
  Jaewoo Jung$^\textrm{1}$ \quad
  Sunghwan Hong$^\textrm{2}$ \quad
  Takuya Narihira$^\textrm{3}$ \quad
  Kazumi Fukuda$^\textrm{3}$ \quad
  Donghwan Shin$^\textrm{1}$\\
  Yuki Mitsufuji$^{\textrm{3},\dagger}$ \quad
  Seungryong Kim$^{\textrm{1},\dagger}$ \\[10pt]
  $^\textrm{1}$KAIST AI \quad $^\textrm{2}$ETH AI Center, ETH Z\"urich \quad $^\textrm{3}$Sony Group Corporation  \\
  {\tt \url{https://cvlab-kaist.github.io/ReMemSplat}}
}

\begin{document}
\twocolumn[{%
\renewcommand\twocolumn[1][]{#1}%
\maketitle

\begin{center}
    \centering
    \captionsetup{type=figure}
    \includegraphics[width=\linewidth]{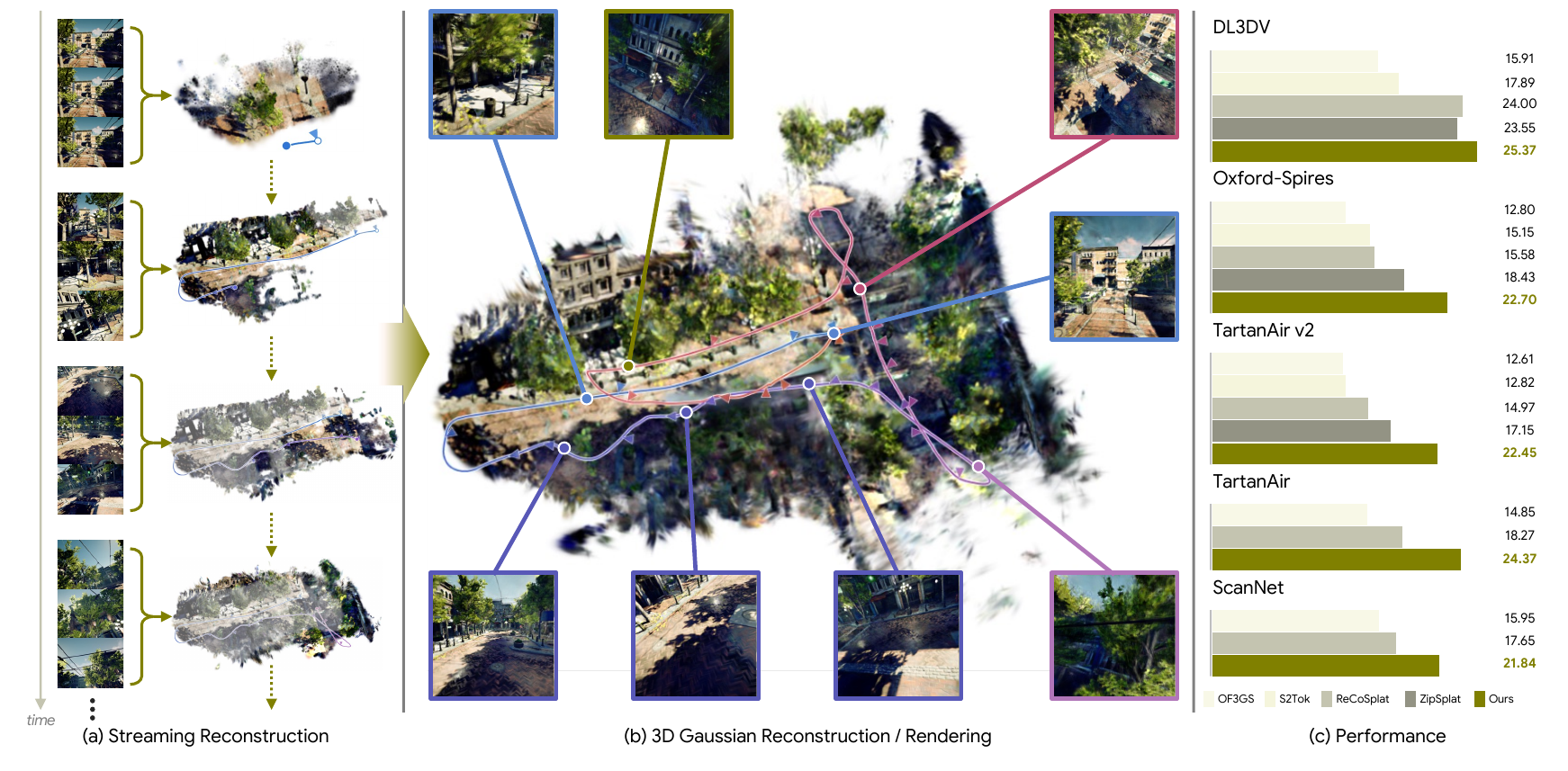}
    \vspace{-20pt}
    \captionof{figure}{\textbf{Teaser.} (a) \textbf{\ours{}} takes a stream of images as input and incrementally reconstructs the scene as 3D Gaussians. (b) The reconstructed 3D Gaussians can be rendered from novel viewpoints, covering long sequences of available video frames. (c) \ours{} outperforms existing offline and streaming methods~\cite{veicht2026zipsplat,cheng2026recosplat,wang2026tttlrm} across diverse datasets, demonstrating its robustness on long sequences.}
    \label{fig:teaser}
\end{center}
}]

\begingroup
  \renewcommand{\thefootnote}{\fnsymbol{footnote}}
  \footnotetext[1]{Equal contribution.}
  \footnotetext[2]{Corresponding author.}
\endgroup

\begin{abstract}
Streaming feed-forward 3D Gaussian Splatting (3DGS) processes a stream of input images, enabling scalable reconstruction of long sequences and scene updates as new observations arrive. However, existing methods predict pixel-aligned Gaussians and therefore generate redundant Gaussians in overlapping regions, which make the representation heavy and expensive, accumulate misalignment across chunks, and interfere with one another, corrupting the renderings of other chunks. In this paper, we present \textbf{\ours{}} (\textbf{Re}trieval from Token \textbf{Mem}ory for Gaussian \textbf{Splat}ting), which extends query-based feed-forward 3DGS with two memories from which each chunk retrieves information of previous chunks, by rendering and by token selection. Since reconstructed regions need not be generated again, \ours{} retrieves previous Gaussians from a 3D Gaussian spatial memory by rendering them into the current views, and initializes queries only in newly observed or poorly reconstructed regions. To better recover these regions, the decoder retrieves relevant tokens from a token memory retrieval. A streaming token refiner further retrieves the existing tokens affected by the current chunk and refines them with the new ones, preventing each chunk from degrading the renderings of the others. Across five datasets, \ours{} outperforms offline and streaming baselines, scales to sequence lengths at which offline methods run out of memory, and supports continual scene updates.
\end{abstract}

\section{Introduction}
\label{sec:intro}
\begin{figure*}[t]
    \centering
    \includegraphics[width=\linewidth]{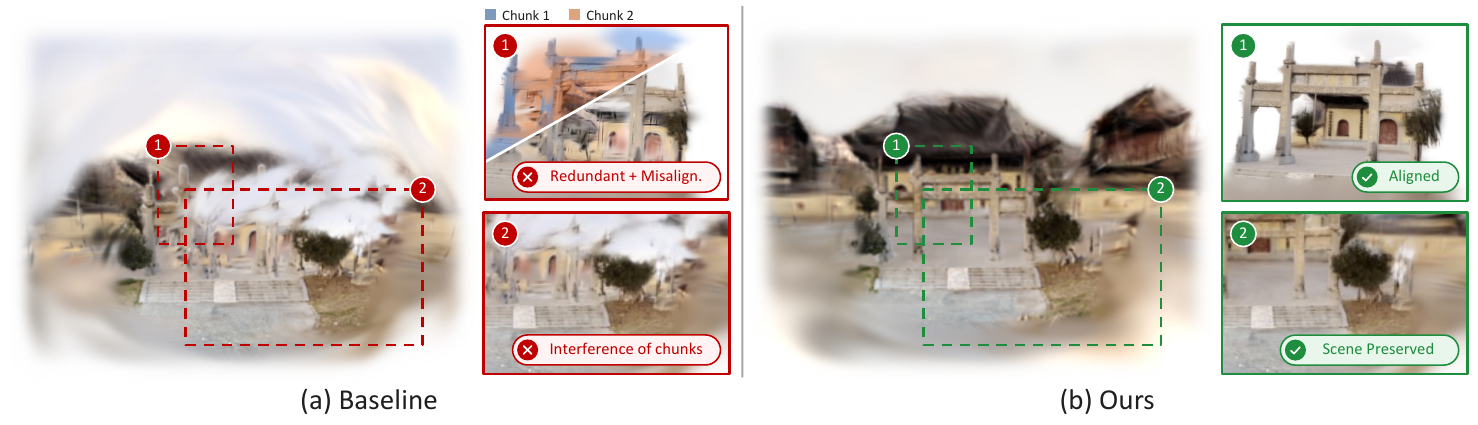}
    \vspace{-20pt}
    \caption{\textbf{Challenges of feed-forward streaming 3DGS~\cite{cheng2026recosplat,wang2026tttlrm}.} Naively predicting Gaussians for each chunk independently causes two problems.
    \textit{(1) Redundant Gaussians} accumulate in overlapping regions, inflating the representation and introducing misalignments that drift across chunks.
    \textit{(2) Interference between chunks} arises when Gaussians with depth errors occlude correct surfaces, corrupting the renderings of other chunks. \ours{} addresses both by generating Gaussians only where needed and refining those that interfere.}
    \label{fig:problems}\vspace{-10pt}
\end{figure*}

Novel view synthesis (NVS) aims to render photorealistic images from unseen viewpoints, with applications in robotics~\cite{lei2025gaussnav,han2026geometric,jeon2026learning}, autonomous driving~\cite{zhou2024drivinggaussian}, AR/VR~\cite{zhai2025splatloc,hong2024unifying,balice2026no}, and spatial understanding~\cite{an2025c3g,kim2026learning,jung2026imagine3d}. Building on 3D Gaussian Splatting (3DGS)~\cite{kerbl20233d}, recent feed-forward methods~\cite{charatan2024pixelsplat,chen2024mvsplat,hong2024pf3plat} predict 3D Gaussians from input images in a single forward pass. However, these methods typically operate \emph{offline}. They process all input views jointly, so their computational cost and memory grow with the number of views, which limits their scalability to large environments and prevents them from updating the reconstruction as new observations arrive or the scene changes.

In contrast, real-world agents perceive their surroundings through continuous image streams, calling for \emph{streaming} reconstruction that integrates observations as they are captured. Streaming feed-forward 3DGS~\cite{cheng2026recosplat,chen2026freestreamgs} handle incoming views in chunks and incrementally merge the predicted Gaussians into the existing representation. Without reprocessing the full image history, they scale to large environments and naturally accommodate new observations.

However, designing such a model poses two challenges, as shown in Fig.~\ref{fig:problems}. \textbf{(1)} Each new chunk must be consistent with the existing scene. Without access to the current scene state, the model can generate redundant Gaussians in overlapping regions, which make the representation heavy and expensive, and their misalignment accumulates as drift across chunks. \textbf{(2)} Each new chunk must also avoid corrupting the rest of the scene. Since Gaussians from multiple chunks contribute to the same pixel through alpha compositing, even a few Gaussians with depth errors can occlude correct surfaces and degrade the rendered views of the combined scene. Such interference rarely arises in streaming pointmap estimation~\cite{wang2025continuous,chen2026geometric}, where an outlier in one chunk barely affects the points predicted for other chunks.


Existing methods~\cite{cheng2026recosplat,chen2026freestreamgs,wang2026tttlrm} carry information from previous chunks forward through mechanisms such as a key-value (KV) cache or test-time training (TTT) layers. However, due to their pixel-aligned predictions, each chunk generates its own Gaussians even for surfaces already observed by previous chunks, leaving the problem of redundant Gaussians in overlapping regions unresolved. To mitigate this, they correct drift with render-and-compare~\cite{cheng2026recosplat} or reduce the redundancy through voxelization~\cite{chen2026freestreamgs}, but these modules do not refine the Gaussians once they are stored, leaving the interference between chunks unaddressed.

To address these challenges, we propose \textbf{\ours{}}, \textbf{Re}trieval from Token \textbf{Mem}ory for Gaussian \textbf{Splat}ting, which extends query-based feed-forward 3DGS with two memories from which each chunk retrieves past information, by rendering and by token selection. Our key insight is that redundancy can be avoided by not regenerating Gaussians in well-reconstructed regions. Since query-based models~\cite{veicht2026zipsplat,ren2026tokengs,an2025c3g,itkin2026globalsplat} decode Gaussians only from their initialized query tokens, we can control where Gaussians are generated by choosing where to initialize the queries. Our \textbf{3D Gaussian spatial memory} retrieves the existing Gaussians by rendering them into the current views, so that queries are initialized only in newly observed or poorly reconstructed regions. The decoder further retrieves relevant tokens from our \textbf{token memory retrieval}, helping the new Gaussians better recover these regions.

We further introduce a \textbf{streaming token refiner} to suppress interference between chunks even when Gaussians are generated only in necessary regions. Since refining the entire scene at every chunk is impractical in long sequences, we target the two main cases where new Gaussians degrade the existing reconstruction and where existing Gaussians degrade the new reconstruction. From the token memory retrieval, we retrieve only the existing Gaussians contributing to the new views and refine them together with the new Gaussians using Point Transformer~\cite{zhao2021point}, distinguishing the two with learnable type embeddings and conditioning on error maps rendered with and without the new Gaussians, revealing their effect on the existing reconstruction.

We validate the effectiveness of \ours{} through extensive NVS experiments on large-scale scenes from TartanAir~\cite{wang2020tartanair}, TartanAir V2~\cite{wang2020tartanair}, DL3DV~\cite{ling2024dl3dv}, Oxford-Spires~\cite{tao2026oxford}, and ScanNet~\cite{dai2017scannet}. \ours{} remains robust to both the number of input views and the chunk size, and outperforms all baselines~\cite{veicht2026zipsplat,cheng2026recosplat,wang2026tttlrm,chen2026freestreamgs} with fewer Gaussians. It also scales to sequence lengths at which offline methods run out of memory, and naturally extends to continual scene updates on CL-Splat~\cite{ackermann2025cl}.

\section{Related Works}
\label{sec:relwork}
\paragrapht{Feed-Forward Streaming Pointmap Estimation.}
Recent feed-forward pointmap estimators~\cite{wang2024dust3r,wang2025vggt,lin2025depth,wang2026vggt, han2026emergent, han2025d} predict pointmaps by processing all input images jointly. Despite strong 3D reconstruction performance, their cost grows rapidly with the number of views, limiting them to small scenes and preventing updates as new images arrive. Recent works thus extend them to the streaming setting using implicit state memory~\cite{wang2025continuous,li2026wint3r,liu2025slam3r,wang20253d}, KV caching~\cite{zhuo2026streaming,yuan2026infinitevggt}, TTT layers~\cite{chen2026ttt3r,zhang2026loger}, or decomposed global and local attention~\cite{chen2026geometric}. While these methods scale to large scenes, they predict pixel-aligned pointmaps for every frame, producing redundant points in overlapping regions, and remain prone to drift over long sequences~\cite{lin2026scal3r}. Moreover, since pointmaps are not rendered, they need not handle interference between chunks, which becomes critical for 3DGS.

\paragrapht{Feed-Forward 3D Gaussian Splatting.}
3D Gaussian Splatting (3DGS)~\cite{kerbl20233d} achieves high-quality novel view synthesis (NVS) with real-time rendering but requires time-consuming per-scene optimization. Feed-forward 3DGS methods avoid this by predicting Gaussians for unseen scenes in a single forward pass, using epipolar transformers~\cite{charatan2024pixelsplat,chen2024mvsplat,hong2024pf3plat}, depth or pointmap priors~\cite{xu2025depthsplat,ye2025no,ye2026yonosplat}, voxelization~\cite{jiang2025anysplat}, or learnable queries~\cite{an2025c3g,ren2026tokengs,itkin2026globalsplat,veicht2026zipsplat}. Unlike pixel-aligned methods, query-based methods decode Gaussians from a compact set of tokens, which we exploit to control where Gaussians are generated. Yet all of them operate offline, and thus neither scale to large scenes nor update the reconstruction as new images arrive.



\paragrapht{Streaming 3D Gaussian Splatting.}
Per-scene optimization methods have extended 3DGS to streaming settings as long video reconstruction~\cite{lin2025longsplat, fu2024colmap} or dense SLAM~\cite{keetha2024splatam,yugay2023gaussian,matsuki2024gaussian,yan2024gs}. By incrementally growing a single map, they avoid adding redundant Gaussians to reconstructed regions. For example, SplaTAM~\cite{keetha2024splatam} adds Gaussians only where the rendered silhouette indicates poor reconstruction, and Gaussian-SLAM~\cite{yugay2023gaussian} where the rendered opacity is low. For efficiency, they also optimize only the Gaussians or keyframes relevant to the current observation~\cite{keetha2024splatam,yan2024gs}. However, they rely on hand-crafted thresholds and per-frame optimization, often with depth sensors.

Recent works extend feed-forward 3DGS to the streaming setting. ReCoSplat~\cite{cheng2026recosplat} adds a KV cache and a reconstruction-based predictor to YoNoSplat~\cite{ye2026yonosplat}, SaLon3R~\cite{guo2026salon3r} and OF$^3$GS~\cite{chen2026freestreamgs} build on streaming pointmap estimators~\cite{wang2025continuous,zhuo2026streaming} and merge Gaussians via voxelization, LongSplat~\cite{huang2026longsplat} and tttLRM~\cite{wang2026tttlrm} re-encode the rendered previous state for consistency, and S2Tok~\cite{li2026s2tok} uses learnable queries as memory to re-estimate Gaussians. However, these methods re-estimate Gaussians even in reconstructed regions, producing redundant Gaussians that cause artifacts despite merging and accumulate errors over long sequences. In contrast, \ours{} generates Gaussians only where needed, learning where from rendered errors and opacity and controlling generation through query initialization rather than per pixel. Together with its memories, this enables large-scene reconstruction with minimal drift.

\section{\ours{}}
\label{sec:method}
\begin{figure*}[t]
    \centering
    \includegraphics[width=\linewidth]{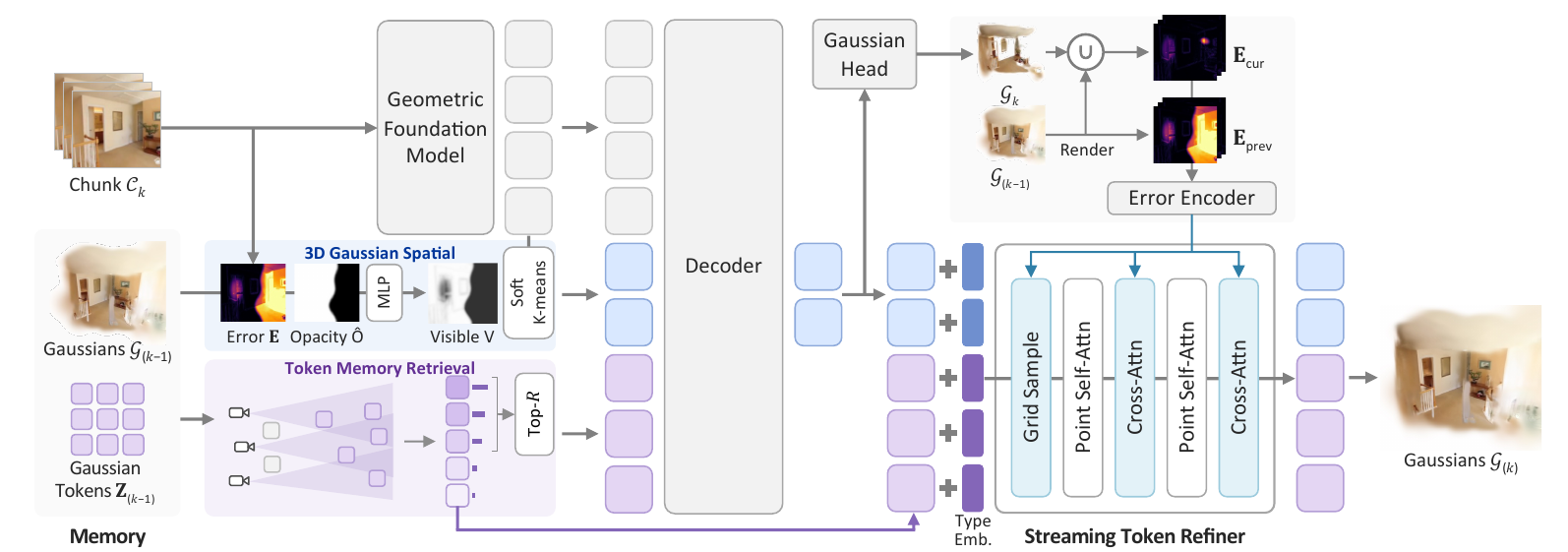}
    \vspace{-20pt}
    \caption{\textbf{Overall architecture of \ours{}.} \ours{} generates Gaussians for each chunk with a query-based network. The 3D Gaussian spatial memory initializes queries only in regions that need reconstruction, the token memory retrieval conditions the decoder on relevant previous tokens, and the refinement module corrects artifacts across chunks.}
    \label{fig:arch}
    \vspace{-10pt}
    
\end{figure*}
We introduce \ours{}, a feed-forward streaming 3DGS model that incrementally reconstructs a scene from a stream of posed images. Instead of re-estimating Gaussians in already well-reconstructed regions, \ours{} generates Gaussians only where they are needed and refines the Gaussians affected by each new chunk to suppress interference between chunks. We first formulate the problem (\S~\ref{subsec:problem}) and describe the base architecture (\S~\ref{subsec:arch}). We then present the 3D Gaussian spatial and token retrieval memories (\S~\ref{subsec:memory}), the streaming token refiner (\S~\ref{subsec:refiner}), and the training losses (\S~\ref{subsec:training}). Fig.~\ref{fig:arch} illustrates overall architecture.

\subsection{Problem Setup}
\label{subsec:problem}
Given a stream of posed frames of a static scene, our goal is to reconstruct the scene as a set of 3D Gaussians $\mathcal{G} = \{\mathbf{G}_i\}$. Each Gaussian $\mathbf{G}_i = \{\mu_i, \sigma_i, \Sigma_i, \mathbf{c}_i\}$ is parameterized by its mean $\mu_i \in \mathbb{R}^3$, opacity $\sigma_i \in [0, 1)$, covariance $\Sigma_i \in \mathbb{R}^{3 \times 3}$, and spherical harmonics coefficients $\mathbf{c}_i \in \mathbb{R}^{3(L+1)^2}$ of degree $L$ for view-dependent RGB colors.

Since we consider the \emph{streaming} setting, where frames arrive sequentially, we divide the stream into $T$ consecutive chunks $\{\mathcal{C}_k\}_{k=1}^{T}$, each containing $S$ frames, \ie, $\mathcal{C}_k = \{(I_k^v, \mathbf{K}_k^v, \mathbf{P}_k^v)\}_{v=1}^{S}$, where $I_k^v \in \mathbb{R}^{H \times W \times 3}$ is the $v$-th image of the $k$-th chunk, and $\mathbf{K}_k^v \in \mathbb{R}^{3 \times 3}$ and $\mathbf{P}_k^v \in \mathrm{SE}(3)$ are its camera intrinsics and extrinsics. For each incoming chunk $\mathcal{C}_k$, the model predicts a set of new Gaussians $\mathcal{G}_k$ and merges it with the previous scene, \ie, $\mathcal{G}_{(k)} = \mathcal{G}_{(k-1)} \cup \mathcal{G}_k$, starting from $\mathcal{G}_{(0)} = \emptyset$. We further refine this merged set to suppress interference between chunks. After all chunks are processed, $\mathcal{G}_{(T)}$ represents the full scene.

 

\subsection{Base Architecture}
\label{subsec:arch}
We build on a query-based feed-forward 3DGS model~\cite{veicht2026zipsplat} that decodes each query token into a cluster of Gaussians. Previous streaming feed-forward 3DGS methods~\cite{cheng2026recosplat,chen2026freestreamgs} adopt pixel-aligned representations~\cite{ye2026yonosplat} to exploit pretrained pointmap estimators~\cite{wang2025vggt}. However, their dense prediction heads~\cite{ranftl2021vision} output Gaussians for every pixel by design, producing redundant Gaussians at the same spatial locations with no direct way to suppress them. In contrast, query-based models generate Gaussians only from the initialized tokens, so we can restrict generation to the necessary regions by initializing tokens only where needed.

Specifically, for each chunk $\mathcal{C}_k$, we first extract multi-frame features $\mathbf{F}_k = \mathcal{E}(\mathcal{C}_k) \in \mathbb{R}^{S \times h \times w \times d}$ using the Depth Anything 3 (DA3)~\cite{lin2025depth} backbone $\mathcal{E}$, which takes both the images and their camera parameters as input. We then group the features into $Q$ clusters with k-means and use the cluster centroids as Gaussian query tokens:
\begin{equation}
    \mathbf{Z}_k = \mathrm{KMeans}(\mathbf{F}_k) \in \mathbb{R}^{Q \times d},
    \label{eq:kmeans}
\end{equation}
each serving as an anchor for the output Gaussians. To recover fine details, a Gaussian decoder $\mathcal{D}$ with alternating self- and cross-attention layers refines the query tokens by attending to the image features,
\begin{equation}
    \mathbf{Z}'_k = \mathcal{D}(\mathbf{Z}_k, \mathbf{F}_k).
    \label{eq:decoder}
\end{equation}
Finally, a shallow MLP head $\mathcal{H}$ decodes each refined token into $M$ Gaussians, yielding $\mathcal{G}_k = \mathcal{H}(\mathbf{Z}'_k)$. These Gaussians are transformed into the global coordinate frame and merged into the current scene $\mathcal{G}_{(k)} = \mathcal{G}_{(k-1)} \cup \mathcal{G}_k$.

However, generating Gaussians for each chunk independently has two limitations. First, Gaussians are regenerated even in regions already reconstructed by previous chunks, producing redundancy. Second, each chunk ignores information from previous chunks, causing misalignment and drift, especially in poorly reconstructed regions. We therefore introduce a 3D Gaussian spatial memory, retrieved by rendering, that restricts query initialization to newly observed or poorly reconstructed regions, and a token memory retrieval that provides the decoder with relevant tokens from previous chunks.

\subsection{Memory Modules}
\label{subsec:memory}
\paragrapht{3D Gaussian Spatial Memory.}
For consistency across chunks, we use the Gaussians reconstructed so far as a spatial memory and retrieve them by rendering into the current views, similar to video world models that condition new chunks on previous content warped into new viewpoints~\cite{seo2026grounding,seo2024genwarp}. We argue that consistency is best maintained by generating Gaussians only where the existing reconstruction is insufficient, rather than regenerating well-reconstructed regions. Query-based models naturally support this, since initializing query tokens in such regions steers generation toward them.

Specifically, for each view of the current chunk, we render the previous scene $\mathcal{G}_{(k-1)}$ into an RGB image $\hat{I}_k^v(\mathcal{G}_{(k-1)})$ and an opacity map $\hat{\mathbf{O}}_k^v(\mathcal{G}_{(k-1)})$, where $\hat{I}_k^v(\mathcal{G})$ and $\hat{\mathbf{O}}_k^v(\mathcal{G})$ denote the image and opacity rendered from a set of Gaussians $\mathcal{G}$ with the camera $(\mathbf{K}_k^v, \mathbf{P}_k^v)$. We then compute the error map $\mathbf{E}_k^v = \|\hat{I}_k^v(\mathcal{G}_{(k-1)}) - I_k^v\|$. The opacity map indicates which pixels are already covered by existing Gaussians, while the error map indicates where they fail to explain the current observation. A shallow MLP $\mathcal{P}_{\mathrm{cov}}$, applied per pixel, fuses the two maps into a coverage map:
\begin{equation}
    \mathbf{A}_k^v = \mathcal{P}_{\mathrm{cov}}\big([\mathbf{E}_k^v; \hat{\mathbf{O}}_k^v(\mathcal{G}_{(k-1)})]\big) \in [0, 1]^{H \times W},
\end{equation}
which estimates how well each pixel is reconstructed. We then replace Eq.~\eqref{eq:kmeans} with weighted k-means,
\begin{equation}
    \mathbf{Z}_k = \mathrm{KMeans}(\mathbf{F}_k;\, 1 - \mathbf{A}_k) \in \mathbb{R}^{Q_k \times d},
\end{equation}
where $\mathbf{A}_k$ stacks the coverage maps of all views at the feature resolution, so that each feature contributes to the centroids in proportion to how much its region still needs reconstruction. We set $Q_k$ proportional to the total weight, with $Q_k = Q$ for the first chunk. The queries thus concentrate on newly observed or poorly reconstructed regions, and the number of Gaussians, $Q_k M$, scales with the amount of new content. Since k-means is not differentiable, we train $\mathcal{P}_{\mathrm{cov}}$ by scaling the opacity of each Gaussian with its coverage weight, together with a regularization loss that penalizes Gaussians in reconstructed regions (\S~\ref{subsec:training}).

\paragrapht{Token Memory Retrieval.}
While the spatial memory retrieves the previous scene by rendering, we also retrieve relevant Gaussian tokens from previous chunks and use them as an additional condition for the Gaussian decoder, helping the new Gaussians better recover poorly reconstructed regions.


We maintain the refined tokens of all previous chunks, $\mathbf{Z}'_{(k-1)} = \bigcup_{k'<k} \mathbf{Z}'_{k'}$, where each token compactly aggregates the DA3 features of its region. Rather than using all of them, we score each token by the number of views in the current chunk into which its Gaussians project, and retrieve the $R$ tokens with the highest scores. Each retrieved token is concatenated with the parameters of its $M$ Gaussians and fused by a shallow MLP $\mathcal{P}_{\mathrm{mem}}$, yielding memory tokens $\mathbf{Z}_k^{\text{mem}} \in \mathbb{R}^{R \times d}$ that encode both learned features and explicit Gaussian parameters. We then extend Eq.~\eqref{eq:decoder} by concatenating the memory tokens with the query tokens,
\begin{equation}
    \mathbf{Z}'_k = \mathcal{D}\big([\mathbf{Z}_k; \mathbf{Z}_k^{\text{mem}}],\, \mathbf{F}_k\big),
\end{equation}
where $[\cdot\,;\cdot]$ denotes concatenation along the token dimension, and $\mathbf{Z}'_k$ retains only the outputs corresponding to $\mathbf{Z}_k$, which are decoded into Gaussians. Attending to the memory tokens lets the decoder reuse what previous chunks have already observed when generating the new Gaussians.



\subsection{Streaming Token Refiner}
\label{subsec:refiner}
Since Gaussians from all chunks are alpha-composited together during rendering, even a single erroneous Gaussian, such as a needle-like Gaussian or one with a misplaced mean, inevitably degrades the renderings of other chunks.

To address this, we introduce a streaming token refiner that refines each Gaussian token with a Point Transformer~\cite{zhao2021point} conditioned on error maps, following~\cite{xu2026resplat}. Refining all Gaussians at every chunk would be ideal but is impractical in a streaming setting, where Gaussians accumulate and the computational cost keeps increasing. Instead, we handle the two cases where interference mainly arises as new Gaussians are generated from incoming images, namely when existing Gaussians degrade the current views and when new Gaussians degrade previous views. For the former, we also use token memory retrieval to retrieve the existing tokens relevant to the current views, but score them by their pixel contribution and keep those above a threshold instead of the top-$R$. For the latter, we distinguish new and existing Gaussians with type embeddings and condition the refiner on error maps rendered with and without the new Gaussians.

Specifically, we retrieve the existing tokens $\mathbf{Z}_k^{\text{sel}} \subseteq \mathbf{Z}'_{(k-1)}$ from the token memory retrieval, scoring each token by the number of pixels its Gaussians contribute to in the current views and keeping those above $\tau$, and refine $\mathbf{Z}_k^{\text{ref}} = \mathbf{Z}'_k \cup \mathbf{Z}_k^{\text{sel}}$ while keeping all other Gaussians fixed. For each view $u \in \mathcal{U}_k$ with image $I^u$, where $\mathcal{U}_k$ combines the $S$ current views with $S_h$ history views randomly sampled from previous chunks, we compute the error maps before and after adding the new Gaussians, $\mathbf{E}^u_{\text{prev}} = \|\hat{I}^u(\mathcal{G}_{(k-1)}) - I^u\|$ and $\mathbf{E}^u_{\text{cur}} = \|\hat{I}^u(\mathcal{G}_{(k)}) - I^u\|$, and encode their concatenation with a ResNet~\cite{he2016deep} encoder $\mathcal{E}_r$ into error features $\mathbf{X}^u = \mathcal{E}_r([\mathbf{E}^u_{\text{prev}}; \mathbf{E}^u_{\text{cur}}])$. For each token $\mathbf{z}_i \in \mathbf{Z}_k^{\text{ref}}$, positioned at the mean $\mathbf{p}_i$ of its Gaussian centers, we bilinearly sample $\mathbf{X}^u$ at the projections of its Gaussians and average over the visible views to obtain $\mathbf{f}_i$. The Point Transformer $\mathcal{T}$ takes $\mathbf{f}_i$, $\mathbf{z}_i$, and a type embedding $\mathbf{t}_i$ that marks whether the token is new or existing, and attends to $\{\mathbf{X}^u\}$ via cross-attention within each block to predict residual updates:
\begin{equation}
\begin{aligned}
    \{\Delta \mathbf{z}_i\}_i &= \mathcal{T}\big(\{(\mathbf{p}_i, [\mathbf{f}_i; \mathbf{z}_i; \mathbf{t}_i])\}_i,\, \{\mathbf{X}^u\}_{u \in \mathcal{U}_k}\big), \\
    \mathbf{z}_i &\leftarrow \mathbf{z}_i + \Delta \mathbf{z}_i.
\end{aligned}
\end{equation}
We decode the updated tokens with $\mathcal{H}$ and repeat this $N_\mathrm{iter}$ times, re-rendering $\mathbf{E}^u_{\text{cur}}$ each time. Since only $\mathbf{Z}_k^{\text{ref}}$ is refined, the cost scales with the new content rather than the entire scene. Further details are described in \S~\textcolor{cvprblue}{A.2}.

\subsection{Training Loss}
\label{subsec:training}

To encourage each chunk to generate Gaussians only in necessary regions, we supervise the new Gaussians $\mathcal{G}_k$ separately from the existing ones. Since $\mathcal{G}_k$ should account only for what $\mathcal{G}_{(k-1)}$ fails to explain, we train its rendering only in regions where the previous scene is inaccurate or not yet covered. Using the error map $\mathbf{E}_k^v$ and the rendered opacity $\hat{\mathbf{O}}_k^v$, we define a binary mask $\mathbf{M}_k^v$ and apply a photometric loss $\ell(\cdot,\cdot)$ only within it,
\begin{align}
    \mathbf{M}_k^v &= \mathds{1}\big[\mathbf{E}_k^v > \epsilon_e \,\lor\, \hat{\mathbf{O}}_k^v < \epsilon_o\big], \\ 
    \mathcal{L}_\mathrm{new} &= \sum_{v=1}^{S} \ell\big(\mathbf{M}_k^v \odot \hat{I}_k^v(\mathcal{G}_k),\, \mathbf{M}_k^v \odot I_k^v\big),
\end{align}
where $\epsilon_e$ and $\epsilon_o$ are thresholds on the error and the opacity, and $\odot$ denotes element-wise multiplication. To keep the new Gaussians consistent with the existing ones and reduce drift, we also apply $\ell$ to the merged scene,
\begin{equation}
\label{eq:photo}
    \mathcal{L}_\mathrm{photo} = \sum_{v=1}^{S} \ell\big(\hat{I}_k^v(\mathcal{G}_{(k)}),\, I_k^v\big).
\end{equation}
Conversely, to prevent new Gaussians from appearing in already reconstructed regions, we penalize their rendered opacity outside the mask,
\begin{equation}
    \mathcal{L}_\mathrm{reg} = \sum_{v=1}^{S} \big\|(1 - \mathbf{M}_k^v) \odot \hat{\mathbf{O}}_k^v(\mathcal{G}_k)\big\|_1.
\end{equation}
Following ZipSplat~\cite{veicht2026zipsplat}, we additionally adopt the cone loss $\mathcal{L}_\mathrm{cone}$ and the geoCE loss $\mathcal{L}_\mathrm{geoCE}$ to regularize the positions of the new Gaussians. Finally, following ReSplat~\cite{xu2026resplat}, we supervise the streaming token refiner with Eq.~\eqref{eq:photo} at every iteration, assigning larger weights to later iterations,
\begin{equation}
    \mathcal{L}_\mathrm{refine} = \sum_{n=1}^{N_\mathrm{iter}} w_n \mathcal{L}_\mathrm{photo}^{(n)}, \quad w_n = \frac{\gamma^{N_\mathrm{iter} - n}}{\sum_{n'=1}^{N_\mathrm{iter}} \gamma^{N_\mathrm{iter} - n'}},
\end{equation}
where $\mathcal{L}_\mathrm{photo}^{(n)}$ denotes Eq.~\eqref{eq:photo} evaluated on the scene after the $n$-th iteration. The overall loss is
\begin{equation}
    \begin{split}
        \mathcal{L}_\mathrm{stream} = {}& \mathcal{L}_\mathrm{new} + \mathcal{L}_\mathrm{photo} + \mathcal{L}_\mathrm{refine} + \lambda_\mathrm{reg} \mathcal{L}_\mathrm{reg} \\
        &+ \lambda_\mathrm{cone} \mathcal{L}_\mathrm{cone} + \lambda_\mathrm{geoCE} \mathcal{L}_\mathrm{geoCE}.
    \end{split}
\end{equation}
\section{Experiments}
\label{sec:exp}
\begin{table*}[!t]
\centering
\caption{\textbf{Quantitative results of novel view synthesis on TartanAir~\cite{wang2020tartanair}.} We evaluate novel view synthesis with varying numbers of input views. \ours{} outperforms both offline and streaming methods. OOM denotes the out-of-memory on a H100 GPU. \textbf{Bold} denotes the best and \underline{underline} denotes the secondary.}
\label{tab:quan_tartanair}
\vspace{-10pt}
\resizebox{\linewidth}{!}{
\begin{tabular}{l|c|cccc|cccc|cccc|cccc}
\toprule
\multirow{2}{*}{Methods} & \multirow{2}{*}{Stream} & \multicolumn{4}{c|}{128 view} & \multicolumn{4}{c|}{256 view} & \multicolumn{4}{c|}{512 view} & \multicolumn{4}{c}{$\sim$2,803 view (All)} \\
&
& PSNR$\uparrow$ & SSIM$\uparrow$ & LPIPS$\downarrow$ & \#G$\downarrow$ & PSNR$\uparrow$ & SSIM$\uparrow$ & LPIPS$\downarrow$ & \#G$\downarrow$ & PSNR$\uparrow$ & SSIM$\uparrow$ & LPIPS$\downarrow$ & \#G$\downarrow$
& PSNR$\uparrow$ & SSIM$\uparrow$ & LPIPS$\downarrow$ & \#G$\downarrow$ \\
\midrule\midrule
DepthSplat~\cite{xu2025depthsplat} & \ding{55} & 18.80& 0.570& 0.419& 14.7M& OOM& OOM& OOM& OOM& OOM& OOM& OOM& OOM& OOM& OOM& OOM& OOM\\
ZPressor~\cite{wang2026zpressor} & \ding{55} & 17.53& 0.538& 0.402& 0.69M& 14.61& 0.426& 0.494& 0.69M& 11.52& 0.300& 0.579& 0.69M& OOM& OOM& OOM& OOM\\
YonoSplat~\cite{ye2026yonosplat} & \ding{55} & 17.93& 0.514& 0.476& 2.32M& 15.30& 0.461& 0.608& 3.48M& 13.02& 0.405& 0.683& 5.86M& OOM& OOM& OOM& OOM\\
C3G~\cite{an2025c3g} & \ding{55} & 16.48& 0.459& 0.619& \textbf{2.04K}& 15.29& 0.448& 0.668& \textbf{2.04K}& 13.92& 0.427& 0.699& \textbf{2.04K}& OOM& OOM& OOM& OOM\\
TokenGS~\cite{ren2026tokengs} & \ding{55} & 23.28& 0.707& 0.412& 0.26M& \underline{21.73}& \underline{0.655} & 0.471& 0.26M& \underline{19.65}& \underline{0.591}& 0.528& 0.26M& OOM& OOM& OOM& OOM\\ 
ZipSplat~\cite{veicht2026zipsplat} & \ding{55} & 20.54 & 0.563& 0.304& 1.33M& 19.38& 0.527& \underline{0.358}& 2.65M& 18.04& 0.500& \underline{0.396}& 5.31M& OOM& OOM& OOM& OOM\\
\midrule
OF$^3$GS~\cite{chen2026freestreamgs} & \ding{51} & 16.32 & 0.486 & 0.517 & 7.21M & 15.11 & 0.443 & 0.575 & 13.95M & 13.59& 0.436& 0.624& 26.9M& OOM& OOM& OOM& OOM\\
S2Tok~\cite{li2026s2tok}  & \ding{51} & 19.06& 0.517& 0.512& \underline{0.08M}& 16.94& 0.468& 0.580& \underline{0.10M}& 14.93& 0.425& 0.619& \underline{0.13M}& 14.85& 0.398& 0.619& \textbf{0.12M}\\
ReCoSplat~\cite{cheng2026recosplat}  &\ding{51} & 20.25& 0.531& 0.388& 6.42M& 19.39& 0.508& 0.433& 12.85M& 18.06& 0.473& 0.475& 25.69M& \underline{18.27}& \underline{0.463}& \underline{0.487}& 35.50M\\
tttLRM~\cite{wang2026tttlrm}  &\ding{51} & \underline{23.45}& \underline{0.759}& \textbf{0.271}& 11.2M& 19.18& 0.593& 0.446& 22.5M& 13.62& 0.443& 0.603& 45.0M& OOM& OOM& OOM& OOM\\
\textbf{\ours{} (Ours)}  & \ding{51} & \textbf{26.66}& \textbf{0.802}& \underline{0.298}& 0.80M& \textbf{25.34}& \textbf{0.778}& \textbf{0.237}& 1.37M& \textbf{23.80}& \textbf{0.739}& \textbf{0.261}& 2.36M& \textbf{24.37}& \textbf{0.731}& \textbf{0.272}& \underline{2.87M}\\
\bottomrule
\end{tabular}}
\end{table*}
\begin{table*}[!t]
\centering
\caption{\textbf{Quantitative results of novel view synthesis on various datasets.} We evaluate novel view synthesis with various datasets, including DL3DV~\cite{ling2024dl3dv}, Oxford-Spries~\cite{tao2026oxford}, TartanAir V2~\cite{wang2020tartanair}, and ScanNet~\cite{dai2017scannet}. \ours{} outperforms both offline and streaming methods. OOM denotes the out-of-memory on a H100 GPU. \textbf{Bold} denotes the best and \underline{underline} denotes the secondary.}
\label{tab:quan_others}
\vspace{-10pt}
\resizebox{\linewidth}{!}{
\begin{tabular}{l|c|cccc|cccc|cccc|cccc}
\toprule
\multirow{2}{*}{Methods} & \multirow{2}{*}{Stream} & \multicolumn{4}{c|}{DL3DV (128 view)} & \multicolumn{4}{c|}{Oxford-Spires (256 view)} & \multicolumn{4}{c|}{TartanAir V2 (512 view)} & \multicolumn{4}{c}{ScanNet ($\sim$1.8K view)} \\
&
& PSNR$\uparrow$ & SSIM$\uparrow$ & LPIPS$\downarrow$ & \#G$\downarrow$ & PSNR$\uparrow$ & SSIM$\uparrow$ & LPIPS$\downarrow$ & \#G$\downarrow$ & PSNR$\uparrow$ & SSIM$\uparrow$ & LPIPS$\downarrow$ & \#G$\downarrow$
& PSNR$\uparrow$ & SSIM$\uparrow$ & LPIPS$\downarrow$ & \#G$\downarrow$ \\
\midrule\midrule
DepthSplat~\cite{xu2025depthsplat} & \ding{55} & 15.98& 0.461& 0.489& 14.7M& OOM& OOM& OOM& OOM& OOM& OOM& OOM& OOM& OOM& OOM& OOM& OOM\\
ZPressor~\cite{wang2026zpressor} & \ding{55} & 18.44 & 0.570& 0.344& 0.69M& 10.30& 0.183& 0.634& 0.69M& 9.76& 0.203& 0.632& 0.39M& OOM& OOM& OOM& OOM\\
YonoSplat~\cite{ye2026yonosplat} & \ding{55} & 20.88& 0.703& \underline{0.280}& 2.38M& 12.04& 0.520& 0.682& 2.08M& 12.08& 0.319& 0.716& 4.7M& OOM& OOM& OOM& OOM\\
C3G~\cite{an2025c3g} & \ding{55} & 15.14& 0.402& 0.629& \textbf{2.04K}& 13.57& 0.511& 0.687& \textbf{2.04K}& 13.06& 0.339& 0.715& \textbf{2.04K}& OOM& OOM& OOM& OOM\\
TokenGS~\cite{ren2026tokengs} & \ding{55} & 20.40& 0.649& 0.410& 0.26M& 17.41& 0.598 & 0.588& 0.26M& 17.05& \underline{0.487}& 0.583& 0.26M& OOM& OOM& OOM& OOM\\ 
ZipSplat~\cite{veicht2026zipsplat} & \ding{55} & 23.55& 0.760& \underline{0.169}& 1.13M& \underline{18.43}& 0.580& \underline{0.395} & 2.65M& \underline{17.15}& 0.450& \underline{0.429}& 5.31M& OOM& OOM& OOM& OOM\\
\midrule
OF$^3$GS~\cite{chen2026freestreamgs} & \ding{51} & 15.91 & 0.436 & 0.562 & 7.19M & 12.80& 0.520& 0.626& 12.9M& 12.61& 0.316& 0.666& 29.3M& OOM& OOM& OOM& OOM\\
S2Tok~\cite{li2026s2tok}  & \ding{51} & 17.89& 0.479& 0.483& \underline{0.06M}& 15.15& 0.496& 0.620& \underline{0.08M}& 12.82& 0.304& \underline{0.648}& 0.12M& 15.95& 0.592& 0.589& \textbf{0.12M}\\
ReCoSplat~\cite{cheng2026recosplat}  &\ding{51} & \underline{24.00}& \underline{0.819}& \textbf{0.168}& 6.42M& 15.58& 0.504& 0.523& 12.85M& 14.97& 0.321& 0.591& 25.69M& \underline{17.65}& \underline{0.661}& \underline{0.473}& 46.44M\\
tttLRM~\cite{wang2026tttlrm}  &\ding{51} & 21.96& 0.674& 0.308& 11.2M& 16.14& \underline{0.604}& 0.507& 22.5M& 13.31& 0.348& 0.632& 45.0M& OOM& OOM& OOM& OOM\\
\textbf{\ours (Ours)}  & \ding{51} & \textbf{25.37}& \textbf{0.832}& \textbf{0.168}& 0.79M& \textbf{22.70}& \textbf{0.728}& \textbf{0.303}& 1.77M& \textbf{22.45}& \textbf{0.628}& \textbf{0.359}& 2.08M& \textbf{21.84}& \textbf{0.813}& \textbf{0.346}& \underline{4.46M}\\
\bottomrule
\end{tabular}}
\end{table*}
\begin{figure*}[!t]
    \centering
    \includegraphics[width=\linewidth]{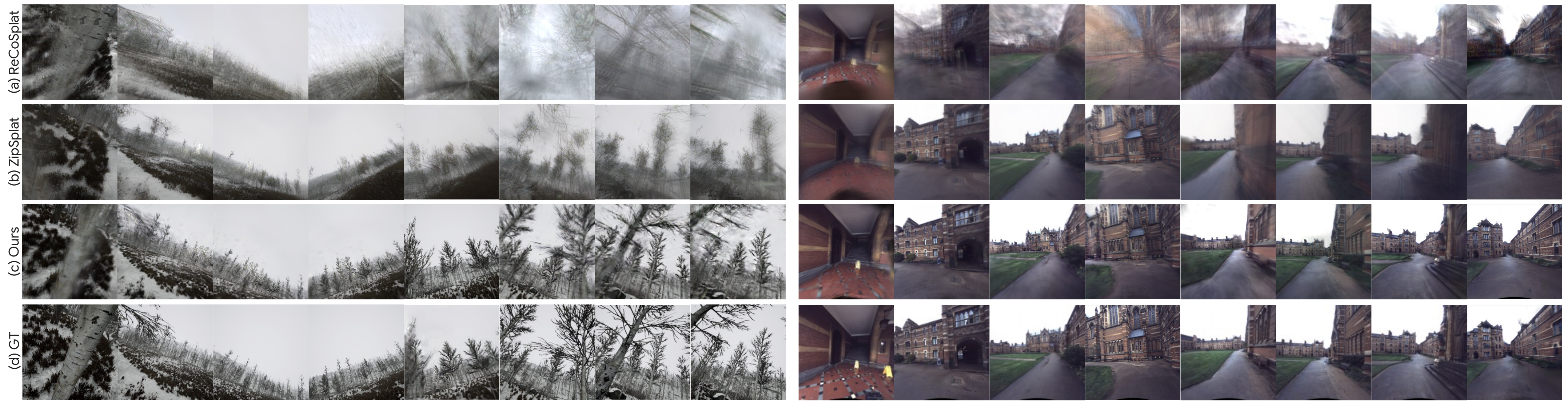}
    \vspace{-15pt}
    \caption{\textbf{Qualitative results of novel view synthesis.} We compare \ours{} with offline and streaming baselines. Existing streaming methods produce ghosting and floaters where redundant Gaussians from different chunks overlap, while \ours{} renders sharper and more consistent images by generating Gaussians only where needed.}
    \vspace{-10pt}
    \label{fig:qual}
\end{figure*}
\subsection{Experimental Details}
\paragrapht{Implementation Details.}
We use Depth Anything 3~\cite{lin2025depth} as the backbone $\mathcal{E}$ and the decoder of ZipSplat~\cite{veicht2026zipsplat} as $\mathcal{D}$. Each token is decoded into $M = 32$ Gaussians, the first chunk uses $Q = 7{,}776$ query tokens, and the token memory retrieval retrieves $R = 2048$ tokens. The streaming token refiner uses $\tau = 0.01$, $S_h = 48$ history views at inference, $N_\mathrm{iter} = 4$, and $\gamma = 0.9$. We set $\lambda_\mathrm{reg} = 0.5$ and $\lambda_\mathrm{cone} = \lambda_\mathrm{geoCE} = 1$.
We train on DL3DV~\cite{ling2024dl3dv} following the sampling strategy of ZipSplat, except that each sample consists of 72 images split into chunks of 6 to 24 images with random sizes. We use AdamW~\cite{loshchilov2017decoupled} with learning rates of $2 \times 10^{-6}$ for the backbone and $2 \times 10^{-5}$ for all other modules, decayed by cosine annealing to 10\% of the initial value. The model is trained for 100K steps with a batch size of 1 per GPU on 4 NVIDIA H100 GPUs. At inference, we use chunks of $S = 24$ images. Further details are in Sec.~\textcolor{cvprblue}{A}.

\paragrapht{Evaluation Protocol.}
We evaluate \ours{} on DL3DV~\cite{ling2024dl3dv}, TartanAir~\cite{wang2020tartanair}, TartanAir V2~\cite{wang2020tartanair}, Oxford-Spires~\cite{tao2026oxford}, and ScanNet~\cite{dai2017scannet}. For DL3DV, we follow the evaluation protocol of ZipSplat~\cite{veicht2026zipsplat} with 128 input views, where context and target views are randomly sampled. To evaluate generalization to long sequences, we test on the other four datasets without fine-tuning, holding out every third frame as a target view and using the rest as input. On TartanAir, we further vary the number of input views among 128, 256, 512, and all frames to analyze scaling with sequence length. We provide ground-truth poses to the baselines that accept them: DepthSplat~\cite{xu2025depthsplat}, ZPressor~\cite{wang2026zpressor}, YonoSplat~\cite{ye2026yonosplat}, TokenGS~\cite{ren2026tokengs}, ZipSplat~\cite{veicht2026zipsplat}, tttLRM~\cite{wang2026tttlrm}, and ReCoSplat~\cite{cheng2026recosplat}. As few baselines take poses as input, we also include pose-free methods and, to avoid penalizing them, align their predictions to the scale of the context view poses and apply the test-time pose alignment of NoPoSplat~\cite{ye2025no}. No other per-scene optimization or post-processing is applied. Further details are in Sec.~\textcolor{cvprblue}{B}.

\subsection{Experimental Results}
\paragrapht{Novel View Synthesis.}
As shown in Tabs.~\ref{tab:quan_tartanair} and~\ref{tab:quan_others}, \ours{} outperforms both offline and streaming baselines across all datasets and numbers of input views. It remains robust even on the longest sequences, where all offline methods run out of memory, and renders higher-quality images than the baselines as shown in Fig.~\ref{fig:qual}.

Existing streaming methods degrade on long sequences, as redundant Gaussians accumulate in overlapping regions and Gaussians with depth errors interfere across chunks. OF$^3$GS~\cite{chen2026freestreamgs} also runs out of memory on long sequences since its KV cache grows with every chunk, and S2Tok~\cite{li2026s2tok} uses a fixed budget of Gaussians, which limits its capacity for large scenes. In contrast, \ours{} generates Gaussians only where needed through the 3D Gaussian spatial memory, better recovers poorly reconstructed regions with the token memory retrieval, and suppresses interference between chunks with the streaming token refiner. As a result, \ours{} achieves the best performance with only 0.44$\times$ as many Gaussians as its baseline, ZipSplat~\cite{veicht2026zipsplat}.

\begin{table}[!t]
\centering
\caption{\textbf{Quantitative results of continual scene update.} Day 0 denotes the initial state of the scene, and Day 1 denotes the same environment after some objects have been moved.}
\label{tab:quan_cont}
\resizebox{\linewidth}{!}{
\begin{tabular}{l|c|ccc|ccc}
\toprule
\multirow{2}{*}{Methods} & \multirow{2}{*}{\shortstack{Per\\scene opt.}} & \multicolumn{3}{c|}{Day 0} & \multicolumn{3}{c}{Day 1} \\
& &PSNR$\uparrow$ & SSIM$\uparrow$ & LPIPS$\downarrow$ &PSNR$\uparrow$ & SSIM$\uparrow$ & LPIPS$\downarrow$ \\
\midrule
\midrule
SplaTAM~\cite{keetha2024splatam} & \ding{51} & 25.15 & \underline{0.865} & 0.206 & 22.62 & 0.866 & 0.210 \\
MonoGS~\cite{matsuki2024gaussian} & \ding{51} & \textbf{29.85} & \textbf{0.933} & \textbf{0.110} & \underline{27.13} & \textbf{0.928} & \underline{0.136} \\
GaME~\cite{yugay2026gaussian} & \ding{51} & \underline{26.46}& 0.855 & \underline{0.151} & \textbf{27.90} & \underline{0.913} & \textbf{0.126}\\
\midrule
ZipSplat~\cite{veicht2026zipsplat} & \ding{55} & 22.80& 0.687& 0.178& 20.19& 0.703& 0.209\\
OF$^3$GS~\cite{chen2026freestreamgs} & \ding{55} & 17.60& 0.560& 0.474& 16.71& 0.575& 0.472\\
S2Tok~\cite{li2026s2tok} & \ding{55} & 19.27& 0.573& 0.434& 19.25& 0.609& 0.411\\
ReCoSplat~\cite{cheng2026recosplat} & \ding{55} & 20.32& 0.667& 0.299& 18.46& 0.690& 0.323\\
tttLRM~\cite{wang2026tttlrm} & \ding{55} & \underline{24.47}& \underline{0.834}& \underline{0.171}& \underline{23.21}& \underline{0.842}& \underline{0.200}\\

\textbf{\ours{} (Ours)} & \ding{55} & \textbf{27.78}& \textbf{0.881}& \textbf{0.137}& \textbf{28.36}& \textbf{0.896}& \textbf{0.143}\\
\bottomrule
\end{tabular}}
\end{table}
\begin{figure*}[!t]
    \centering
    \includegraphics[width=\linewidth]{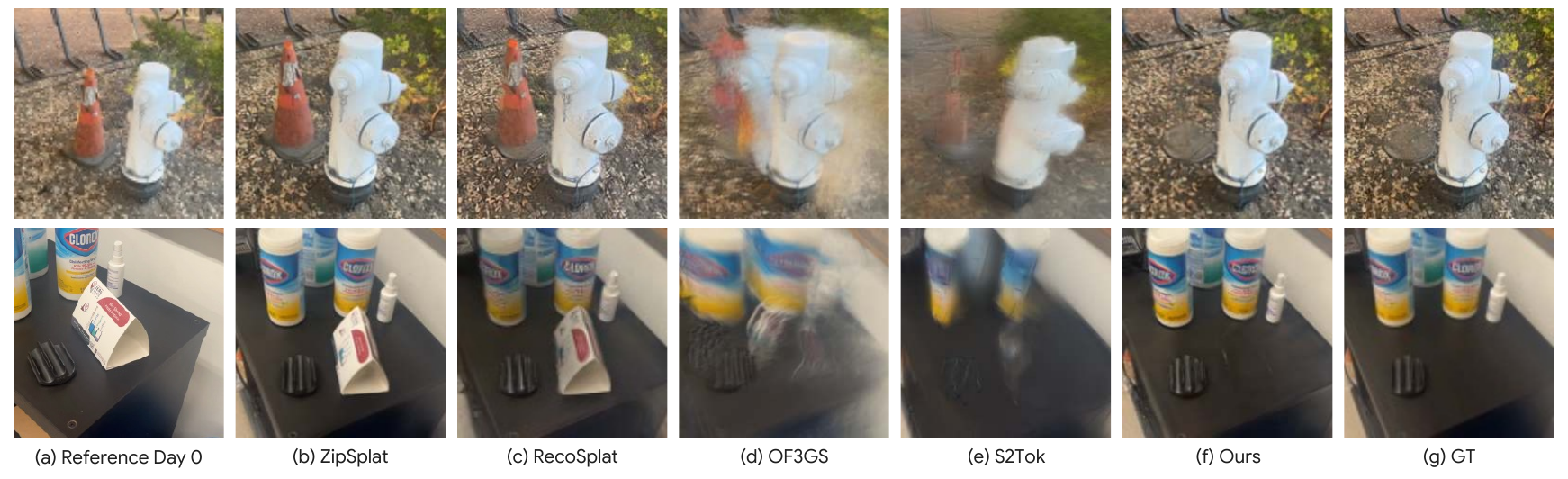}
    \vspace{-20pt}
    \caption{\textbf{Qualitative results of novel view synthesis on CL-Splats dataset~\cite{ackermann2025cl}.} Objects removed in Day 1 should disappear from the scene which are shown in Day 0 (a). Existing methods leave outdated Gaussians behind, as they cannot refine existing Gaussians or generate too many pixel-aligned Gaussians to remove, whereas \ours{} removes them by refining the relevant existing tokens.}
    \label{fig:cont_qual}
    \vspace{-10pt}
    
\end{figure*}
\paragrapht{Continual Scene Update.}
Since \ours{} updates the scene with each new chunk, it naturally extends to continual reconstruction, where the scene changes over time as objects are removed, added, or moved. We evaluate this on the CL-Splat benchmark~\cite{ackermann2025cl}, where each scene consists of Day 0, the initial state captured as a long image sequence, and Day 1, the same environment after some objects are moved. When processing Day 1, we do not use Day 0 frames as history views for the refiner, since they no longer reflect the current scene. As shown in Tab.~\ref{tab:quan_cont} and Fig.~\ref{fig:cont_qual}, \ours{} outperforms all feed-forward baselines. Offline methods cannot update an existing reconstruction with new observations, so their Day 1 results degrade. Streaming methods struggle to reflect scene changes, especially when objects are moved away, since outdated Gaussians remain in the scene. In contrast, the streaming token refiner updates the existing Gaussians that conflict with the new observations, allowing \ours{} to reflect these changes. \ours{} also performs competitively with per-scene optimization methods for continual reconstruction~\cite{yugay2026gaussian}, which require lengthy optimization for each scene. For these SLAM-based methods, we provide the same input poses as ours and disable their pose estimation modules.

\begin{figure}[!t]
    \centering
    \includegraphics[width=\linewidth]{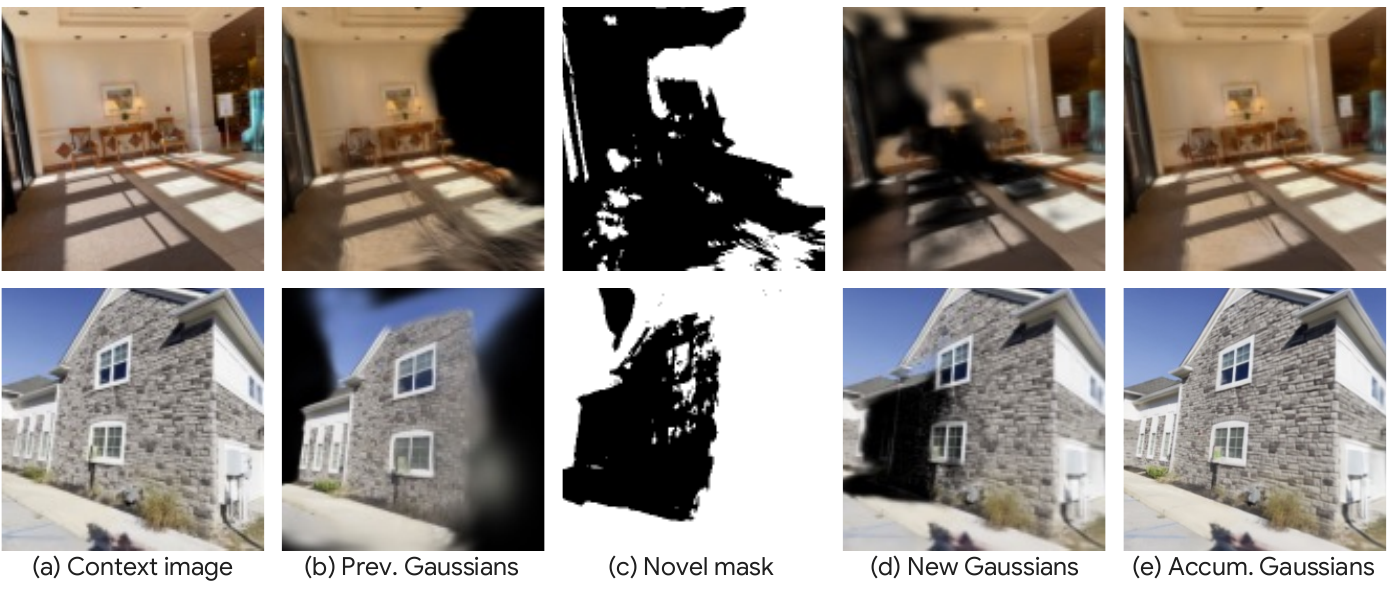}
    \vspace{-20pt}
    \caption{\textbf{Analysis of novel masks.} Given a context image (a) and the rendering of the previously reconstructed Gaussians (b), our model predicts a novel mask (c) from their discrepancy. Gaussians are then generated only within the masked regions (d) and accumulated into the existing scene (e).}
    \label{fig:analysis_global}
    \vspace{-10pt}
\end{figure}
\begin{figure}[t]
    \centering
    \includegraphics[width=\linewidth]{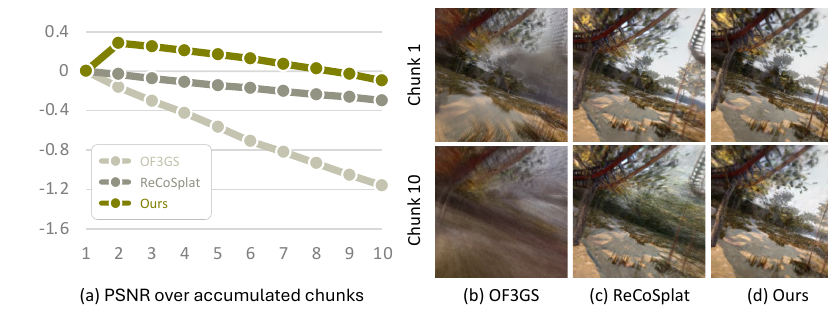}
    \vspace{-20pt}
    \caption{\textbf{Analysis of chunk accumulation.} We plot the PSNR change of views from earlier chunks as subsequent chunks are added, along with qualitative results. While the baselines steadily degrade earlier views, \ours{} keeps them stable and, in some cases, even improves them.}
    \label{fig:analysis_accum}
    \vspace{-10pt}
\end{figure}
\subsection{Analysis}

\paragrapht{Analysis of Coverage Maps.}
Fig.~\ref{fig:analysis_global} shows that the 3D Gaussian spatial memory completes the scene without duplicating existing Gaussians. We first render the accumulated Gaussians $\mathcal{G}_{(k-1)}$ into the current views (b) and compute the error map from their discrepancy with the input images (a), which $\mathcal{P}_{\mathrm{cov}}$ combines with the rendered opacity into the coverage map (c). Since query tokens are initialized in regions of low coverage, the new Gaussians $\mathcal{G}_k$ are generated only in newly observed or poorly reconstructed regions (d) and merged into the scene $\mathcal{G}_{(k)}$ (e), leaving well-reconstructed regions untouched.

\begin{table}[!t]
\centering
\caption{\textbf{Ablation studies on core components.}}
\label{tab:ablation_main}
\vspace{-10pt}
\resizebox{\linewidth}{!}{
\begin{tabular}{ccc|ccc}
\toprule
\multirow{2}{*}{\shortstack{3D Gaussian \\ Spatial Memory}} & \multirow{2}{*}{\shortstack{Token Retrieval \\ Memory}} & \multirow{2}{*}{\shortstack{Streaming \\ Token Refiner}} & \multirow{2}{*}{PSNR$\uparrow$} & \multirow{2}{*}{SSIM$\uparrow$} & \multirow{2}{*}{LPIPS$\downarrow$}\\
&&&&& \\
\midrule
\midrule
\multicolumn{3}{l|}{Baseline} & 19.38& 0.527& 0.358\\
\midrule
\ding{55} & \ding{55} & \ding{55} & 15.88& 0.517& 0.470\\
\ding{51} & \ding{55} & \ding{55} & 22.75& 0.686& 0.312\\
\ding{51} & \ding{51} & \ding{55} & 22.96& 0.689& 0.309\\
\midrule
\ding{51} & \ding{51} & \ding{51} & \textbf{25.34}& \textbf{0.778}& \textbf{0.237}\\

\bottomrule
\end{tabular}}
\vspace{-10pt}
\end{table}

\paragrapht{Analysis of Accumulated Chunks.}
To analyze how new Gaussians affect previous reconstruction, we measure the PSNR change of earlier-chunk views as subsequent chunks are processed (Fig.~\ref{fig:analysis_accum}). For the baselines, PSNR steadily drops as chunks accumulate, since new Gaussians in overlapping regions occlude or corrupt the existing reconstruction. In contrast, \ours{} largely preserves the quality of earlier views and sometimes improves it, for two reasons. First, the spatial memory generates Gaussians only in newly observed or poorly reconstructed regions, so they rarely interfere with earlier views. Second, the streaming token refiner updates existing Gaussians contributing to new views, letting later chunks correct earlier reconstructions.

\subsection{Ablation Studies}
Tab.~\ref{tab:ablation_main} analyzes each component on TartanAir with 256 input views. Without any component, our model reduces to ZipSplat~\cite{veicht2026zipsplat} applied to each chunk independently, which performs far worse than offline ZipSplat, as redundant and misaligned Gaussians from different chunks interfere with one another. The 3D Gaussian spatial memory brings the largest gain and even surpasses offline ZipSplat, showing that initializing queries only where needed effectively suppresses redundant Gaussians. Token memory retrieval serves two roles. In the decoder, new queries attend to the top-$R$ relevant tokens from previous chunks, which slightly improves all metrics, as it mainly helps poorly reconstructed regions that occupy only a small portion of each view. In the refiner, only the existing tokens whose Gaussians contribute to the current views are selected, which is indispensable, since otherwise the refiner must process all accumulated tokens and runs out of memory. Finally, the streaming token refiner yields another large gain, showing that suppressing interference between chunks is crucial when Gaussians from all chunks are alpha-composited together. Further ablations are in Sec.~\textcolor{cvprblue}{D}.

\section{Conclusion}
\label{sec:conclusion}
We presented \ours{}, a query-based feed-forward model for streaming 3DGS that reconstructs large scenes from image streams by generating Gaussians only where needed. The 3D Gaussian spatial memory renders the existing reconstruction to initialize queries only in newly observed or poorly reconstructed regions, and token retrieval memory feeds relevant tokens from previous chunks to the decoder to better recover them. The streaming token refiner further suppresses interference between chunks by refining only the Gaussians affected by each new chunk. Experiments show that \ours{} outperforms offline and streaming methods across diverse datasets with fewer Gaussians, scales to sequence lengths where offline methods run out of memory, and supports continual scene updates.

\newpage


{
    \small
    \bibliographystyle{ieeenat_fullname}
    \bibliography{main}
}

\clearpage
\setcounter{page}{1}
\appendix
\maketitlesupplementary

\section*{Overview}
This supplementary material provides additional implementation details, analyses, and qualitative results that could not be included in the main paper due to space constraints. It is organized as follows.

\begin{itemize}
  \item \S~\ref{sec:supp_pipeline} describes the detailed pipeline of \ours{}, including the 3D Gaussian spatial memory, the token retrieval memory, and the streaming token refiner.
  \item \S~\ref{sec:supp_eval} details the evaluation protocols on DL3DV, TartanAir, TartanAir V2, Oxford-Spires, and ScanNet, as well as the continual scene update setting on the CL-Splats dataset.
  \item \S~\ref{sec:add_analysis} provides additional analyses on offline refinement, token retrieval, chunk size, and computational cost.
  \item \S~\ref{sec:add_ablation} presents additional ablation studies on the 3D Gaussian spatial memory, the token retrieval memory, and the streaming token refiner.
  \item \S~\ref{sec:add_qual} shows additional qualitative results.
  \item \S~\ref{sec:limitation} discusses the limitations of our work.
\end{itemize}

We strongly encourage watching the \textbf{supplementary video}, which visualizes the streaming reconstruction process of \ours{}, showing how the scene grows as new chunks arrive, and compares its novel view synthesis results with those of the baselines.

\section{Detailed Pipeline}
\label{sec:supp_pipeline}

\subsection{Base Architecture Details}
\paragrapht{Geometric Feature Encoding.}
The backbone encodes the images of chunk $\mathcal{C}_k$ together with their cameras,
\begin{equation}
    \mathbf{F}_k = \mathcal{E}\big(\{(I_k^v, \mathbf{K}_k^v, \mathbf{P}_k^v)\}_{v=1}^{S}\big) \in \mathbb{R}^{S \times h \times w \times d},
\end{equation}
where $h = w = 18$ for a patch size of 14. We flatten the views and patch positions and denote the feature of the $j$-th patch as $\mathbf{F}_{k,j}$ for $j = 1, \dots, Shw$.

\paragrapht{Coverage Prediction.}
From the second chunk on, we render $\mathcal{G}_{(k-1)}$ into each view of $\mathcal{C}_k$ and compute the opacity $\hat{\mathbf{O}}_k^v$ and the error map $\mathbf{E}_k^v$. For each patch $j$, let $\mathbf{o}_j$ and $\mathbf{e}_j$ collect the transparency $1 - \hat{\mathbf{O}}_k^v$ and the error $\mathbf{E}_k^v$ of the pixels inside the patch. The coverage and the clustering weight of the patch are
\begin{equation}
    \mathbf{A}_{k,j} = \mathrm{sigmoid}\big(\mathcal{P}_{\mathrm{cov}}([\mathbf{o}_j; \mathbf{e}_j])\big), \quad w_j = 1 - \mathbf{A}_{k,j}.
\end{equation}
A patch that is already well reconstructed thus receives a small weight, whereas a newly observed or poorly reconstructed patch receives a large weight.

\paragrapht{Weighted Query Clustering.}
We set the number of queries proportional to the total weight,
\begin{equation}
    Q_k = \Big\lceil \rho \sum_{j=1}^{Shw} w_j \Big\rceil,
\end{equation}
with $\rho = 0.8$, so that the number of new tokens follows the amount of content that still needs to be reconstructed. We then cluster the patch features with hard weighted k-means, alternating the assignment and update steps
\begin{equation}
    c(j) = \operatorname*{arg\,min}_{q} \big\|\mathbf{F}_{k,j} - \mathbf{m}_q\big\|_2, \quad \mathbf{m}_q = \frac{\sum_{j \in \mathcal{S}_q} w_j \mathbf{F}_{k,j}}{\sum_{j \in \mathcal{S}_q} w_j},
\end{equation}
where $\mathcal{S}_q = \{j \mid c(j) = q\}$. 

Each cluster yields one query token $\mathbf{z}_q = \mathbf{m}_q$ and a gate $g_q = \frac{1}{|\mathcal{S}_q|}\sum_{j \in \mathcal{S}_q} w_j$, and clusters with $g_q < \delta$ are discarded. The clustering runs without gradients. Since the assignment $c(j)$ is not differentiable, $\mathcal{P}_{\mathrm{cov}}$ cannot be trained through the clustering. Instead, we scale the opacity of every Gaussian decoded from $\mathbf{z}_q$ by its gate, $\sigma \leftarrow g_q \sigma$, so that the rendering losses reach $\mathcal{P}_{\mathrm{cov}}$ through $g_q$. Together with $\mathcal{L}_\mathrm{reg}$, this teaches $\mathcal{P}_{\mathrm{cov}}$ to assign low weights to regions that are already reconstructed.

\paragrapht{Memory Retrieval.}
For each token $\mathbf{z}_i \in \mathbf{Z}'_{(k-1)}$ with Gaussians $\mathcal{G}(\mathbf{z}_i)$, we count the current views into which its Gaussians project,
\begin{equation}
    s_i = \sum_{v=1}^{S} \mathds{1}\big[\pi_v(\mathcal{G}(\mathbf{z}_i)) \cap \Omega \neq \emptyset\big],
\end{equation}
where $\pi_v$ projects the Gaussian centers into view $v$ and $\Omega$ is the image domain. We retrieve the $R$ tokens with the highest scores, breaking ties at random, and fuse each with the parameters of its $M$ Gaussians,
\begin{equation}
    \mathbf{z}_i^{\text{mem}} = \mathcal{P}_{\mathrm{mem}}\big([\mathbf{z}_i; \mathrm{vec}(\mathcal{G}(\mathbf{z}_i))]\big).
\end{equation}
Including the Gaussian parameters lets the memory tokens carry the exact geometry of the existing scene in addition to its features.

\paragrapht{Transformer Decoding.}
Each decoder block updates the query tokens $\mathbf{Z}$ as
\begin{align}
    \mathbf{Z} &\leftarrow \mathbf{Z} + \mathrm{SA}\big(\mathbf{Z}, [\mathbf{Z}; \mathbf{Z}_k^{\text{mem}}]\big), \\
    \mathbf{Z} &\leftarrow \mathbf{Z} + \mathrm{CA}(\mathbf{Z}, \mathbf{F}_k), \\
    \mathbf{Z} &\leftarrow \mathbf{Z} + \mathrm{FFN}(\mathbf{Z}),
\end{align}
where $\mathrm{SA}(\mathbf{X}, \mathbf{Y})$ and $\mathrm{CA}(\mathbf{X}, \mathbf{Y})$ denote attention with queries from $\mathbf{X}$ and keys and values from $\mathbf{Y}$. The memory tokens thus serve only as keys and values. They are not updated and are discarded after the last block, which yields $\mathbf{Z}'_k$.

\paragrapht{Gaussian Head.}
The head decodes each token into $M = 32$ Gaussians,
\begin{equation}
    \{(\mu_{q,m}, \Sigma_{q,m}, \sigma_{q,m}, \mathbf{c}_{q,m})\}_{m=1}^{M} = \mathcal{H}(\mathbf{z}'_q),
\end{equation}
consisting of the mean, covariance, opacity, and color. The means are then transformed into the global coordinate frame, $\mu_{q,m} \leftarrow \mathbf{T}_k \mu_{q,m}$, where $\mathbf{T}_k$ is the transformation from the chunk to the global coordinate frame, with the rotations transformed accordingly, and the resulting $\mathcal{G}_k$ is merged into the scene.

\subsection{Streaming Token Refiner Details}
\label{subsec:supp_refiner}

\paragrapht{Token Selection.}
For each existing token, we count the pixels in the current views to which its Gaussians contribute,
\begin{equation}
    n_i = \sum_{v=1}^{S} \sum_{\mathbf{x} \in \Omega} \mathbb{1}\Big[\sum_{g \in \mathcal{G}(\mathbf{z}_i)} \omega_g^v(\mathbf{x}) > \tau\Big],
\end{equation}
where $\omega_g^v(\mathbf{x})$ is the alpha-blending weight of Gaussian $g$ at pixel $\mathbf{x}$ in view $v$, so that a pixel counts only if the accumulated blending weight of the token exceeds $\tau$. We select every existing token that contributes to at least one pixel, $\mathbf{Z}_k^{\text{sel}} = \{\mathbf{z}_i \in \mathbf{Z}'_{(k-1)} \mid n_i > 0\}$, and refine $\mathbf{Z}_k^{\text{ref}} = \mathbf{Z}'_k \cup \mathbf{Z}_k^{\text{sel}}$. While both the decoder and the refiner retrieve from the token memory retrieval, the decoder scores tokens by the number of views they are visible in and takes the top-$R$, whereas the refiner keeps every token that visibly contributes to the current views, so that none of them is left unrefined.

\paragrapht{Error Encoding.}
The view set $\mathcal{U}_k$ consists of the $S$ current views and $S_h$ history views randomly sampled from previous chunks. For each $u \in \mathcal{U}_k$, we encode the error maps rendered without and with the new Gaussians,
\begin{equation}
    \mathbf{X}^u = \mathcal{E}_r\big([\mathbf{E}^u_{\text{prev}}; \mathbf{E}^u_{\text{cur}}]\big).
\end{equation}
Since $\mathcal{G}_{(k-1)}$ does not change during refinement, $\mathbf{E}^u_{\text{prev}}$ is rendered once, whereas $\mathbf{E}^u_{\text{cur}}$ is re-rendered at every iteration.

\paragrapht{Feature Sampling.}
For each token $\mathbf{z}_i \in \mathbf{Z}_k^{\text{ref}}$, we sample the error features at the projections of its Gaussians and average them,
\begin{equation}
    \mathbf{f}_i = \frac{1}{M |\mathcal{V}_i|} \sum_{u \in \mathcal{V}_i} \sum_{m=1}^{M} \mathbf{X}^u\big(\pi_u(\boldsymbol{\mu}_{i,m})\big),
\end{equation}
where $\mathcal{V}_i \subseteq \mathcal{U}_k$ is the set of views in which the token is visible and $\mathbf{X}^u(\cdot)$ denotes bilinear sampling. We also place each token at the mean of its Gaussian centers, $\mathbf{p}_i = \frac{1}{M} \sum_{m} \boldsymbol{\mu}_{i,m}$.

\paragrapht{Point Transformer Update.}
We embed each token as $\mathbf{h}_i = \mathrm{Linear}([\mathbf{f}_i; \mathbf{z}_i; \mathbf{t}_i])$, where $\mathbf{t}_i$ is the type embedding of new or existing tokens. Following Point Transformer~\cite{zhao2021point}, each block first applies vector attention over the $K$ nearest tokens $\mathcal{N}(i)$ in terms of $\mathbf{p}_i$,
\begin{equation}
\begin{aligned}
    \mathbf{h}_i &\leftarrow \mathbf{h}_i + \sum_{j \in \mathcal{N}(i)} a_{ij} \odot \big(\nu(\mathbf{h}_j) + \boldsymbol{\delta}_{ij}\big), \\
    a_{ij} &= \mathrm{softmax}_j\big(\xi(\varphi(\mathbf{h}_i) - \psi(\mathbf{h}_j) + \boldsymbol{\delta}_{ij})\big), \\
    \boldsymbol{\delta}_{ij} &= \theta(\mathbf{p}_i - \mathbf{p}_j),
\end{aligned}
\end{equation}
where $\varphi$, $\psi$, and $\nu$ are linear projections and $\xi$ and $\theta$ are MLPs. Each block then attends to the error features of all views and applies a feed-forward layer,
\begin{equation}
    \mathbf{h}_i \leftarrow \mathbf{h}_i + \mathrm{CA}\big(\mathbf{h}_i, \{\mathbf{X}^u\}_{u \in \mathcal{U}_k}\big), \quad \mathbf{h}_i \leftarrow \mathbf{h}_i + \mathrm{FFN}(\mathbf{h}_i).
\end{equation}
The local attention lets new and existing tokens covering the same region resolve their conflicts jointly, and the cross-attention lets each token inspect errors beyond its own projections. A final linear layer predicts the residual $\Delta \mathbf{z}_i$.

\paragrapht{Iterative Refinement.}
We repeat the update for $n = 1, \dots, N_\mathrm{iter}$,
\begin{equation}
    \mathbf{z}_i^{(n)} = \mathbf{z}_i^{(n-1)} + \Delta \mathbf{z}_i^{(n)}, \quad \mathcal{G}(\mathbf{z}_i^{(n)}) = \mathcal{H}(\mathbf{z}_i^{(n)}),
\end{equation}
replacing the Gaussians of each refined token in $\mathcal{G}_{(k)}$ and re-rendering $\mathbf{E}^u_{\text{cur}}$ before the next iteration. After the last iteration, the refined tokens overwrite their previous versions in the memory, so later chunks retrieve the corrected state. All tokens outside $\mathbf{Z}_k^{\text{ref}}$ remain unchanged.

\subsection{Inference Details}
\label{subsec:supp_inference}
\paragrapht{Hyperparameters.}
We use a chunk size of $S = 24$, $M = 32$ Gaussians per token, $\rho = 0.8$, and $R = 2048$ retrieved tokens. The refiner uses up to $S_h = 48$ history views and $N_\mathrm{iter} = 4$ iterations by default, both of which can be adjusted at inference to trade quality for speed.
\section{Evaluation Protocol}
\label{sec:supp_eval}
\subsection{Novel View Synthesis}
\paragrapht{Common Setting.}
For every sequence, we hold out every third frame as a target view and feed the remaining frames to the model in temporal order. All methods that accept camera poses as input receive the ground-truth camera poses and intrinsics. We resize each image so that its shorter side is 252 pixels, center-crop it to $252 \times 252$, and adjust the intrinsics accordingly. \ours{} processes the input views in chunks of 24. After the last chunk, we render the final reconstruction at all target views and compute PSNR, SSIM, and LPIPS with a VGG backbone, averaging the metrics over sequences. All experiments use a fixed random seed and bfloat16 precision.

\paragrapht{DL3DV.}
We follow the evaluation protocol of ZipSplat~\cite{veicht2026zipsplat} with 128 input views, where the context and target views are randomly sampled.

\paragrapht{TartanAir.}
We select the first three Easy trajectories, sorted by name, from each of the 18 environments, resulting in 54 sequences. For each setting, we take the first $H$ consecutive frames with $H \in \{192, 384, 768\}$, which yields 128, 256, and 512 input views, and also use the full sequences. Sequences shorter than $H$ are skipped, leaving 54, 48, and 30 sequences for the three settings.

\paragrapht{TartanAir V2.}
We take the first trajectory of each environment in the Easy split and use the front left camera, a $640 \times 640$ pinhole camera with a field of view of $90^\circ$. Among the 61 environments with at least 768 frames, we select 20 environments at equal intervals in alphabetical order. From each trajectory, we sample 768 frames uniformly over the entire trajectory, which yields 512 input views and 256 target views.

\paragrapht{Oxford-Spires.}
We use the front camera (cam0) of the 12 sequences with at least 384 frames, namely \textit{keble-college-01 to 05, blenheim-palace-01, 03, and 04, bodleian-library-01, and christ-church-01, 02, and 04}. We take the first 384 frames of each sequence, which yields 256 input views and 128 target views. Following the novel view synthesis benchmark of Oxford-Spires, we undistort the fisheye images into pinhole images before resizing.

\paragrapht{ScanNet.}
We use the 22 scenes of the ScanNet v2 test split (scene0707 to scene0806) with at least 3{,}000 frames, namely scenes 0711, 0712, 0721, 0736, 0737, 0739, 0744, 0747, 0752, 0753, 0754, 0755, 0756, 0757, 0761, 0766, 0768, 0770, 0776, 0784, 0785, and 0793. We subsample every third frame of the full sequence and discard frames without valid ground-truth poses, which yields 664 to 1{,}853 input views per scene.

\paragrapht{Pose-Free Baselines.}
Since few baselines take camera poses as input, we also compare with pose-free methods and evaluate them as favorably as possible. For the methods that predict camera poses, namely C3G~\cite{an2025c3g}, OF$^3$GS~\cite{chen2026freestreamgs}, and S2Tok~\cite{li2026s2tok}, the predicted reconstruction lies in an arbitrary coordinate frame and scale. We therefore first align the scale of their predicted input poses to the ground-truth poses and transform the predicted Gaussians into the ground-truth frame. Since the remaining pose errors would still penalize these methods at the target views, we further apply the test-time pose optimization of NoPoSplat~\cite{ye2025no}, which optimizes the camera of each target view with a photometric loss for 500 Adam steps with a learning rate of $3 \times 10^{-3}$ while keeping the Gaussians frozen. This alignment is applied only to the pose-free baselines, and \ours{} as well as the pose-required baselines are evaluated directly with the ground-truth poses.

\subsection{Continual Scene Update}
\label{subsec:supp_continual}

\paragrapht{Dataset and Split.}
We use the five real-world scenes of the CL-Splats dataset~\cite{ackermann2025cl}, namely cone, cupboard, desk, room, and shelf. Each scene is captured twice, before (Day 0) and after (Day 1) some objects are moved, and both days are registered in a single COLMAP reconstruction with pinhole cameras. Since no official test split is provided, we follow the common practice of 3DGS and hold out every eighth frame of each day in capture order as a test view, using the remaining frames as input.

\paragrapht{Inputs and Evaluation.}
The input stream consists of the Day 0 frames followed by the Day 1 frames, each in capture order. All methods receive the COLMAP poses and intrinsics, and the images are center-cropped and resized to $252 \times 252$. Depth from DA3~\cite{lin2025depth}, aligned to the scale of the given poses, is computed once and shared by all methods that require depth. \ours{} processes the stream in chunks of 24 views, and no chunk spans both days. We evaluate the reconstruction twice, rendering the Day 0 test views after the last Day 0 chunk and the Day 1 test views after the last Day 1 chunk. Methods that process all views at once, including the offline and per-scene optimization methods, are run separately on the Day 0 inputs and on the inputs of both days. Since the public ReCoSplat checkpoint uses a $224 \times 224$ crop, we resize all renderings and ground-truth images to $224 \times 224$ before computing PSNR, SSIM, and LPIPS, so that every method is evaluated on the same field of view. We average the metrics over the test views of each scene and then over the five scenes.

\paragrapht{Our Setting.}
When processing Day 1, the refiner draws its history views only from the Day 1 frames observed so far, since Day 0 frames no longer reflect the current scene.

\paragrapht{Feed-Forward Baselines.}
For ZipSplat~\cite{veicht2026zipsplat}, we feed all input views at once. ReCoSplat~\cite{cheng2026recosplat} is run in its posed and calibrated mode with chunks of 24 views. OF$^3$GS~\cite{chen2026freestreamgs} and S2Tok~\cite{li2026s2tok} are pose-free, so we align a single global scale to the input views. Since the reconstructions of OF$^3$GS and S2Tok remain slightly misaligned with the ground-truth frame, we report their results with test-time pose optimization, which refines the camera of each test view from the ground-truth pose for 500 Adam steps with a learning rate of $3 \times 10^{-3}$ while keeping the Gaussians frozen.

\begin{table*}[!t]
\centering
\caption{\textbf{Analysis of the effectiveness of offline refinement.}}
\label{tab:zip_resplat}
\vspace{-10pt}
\resizebox{\linewidth}{!}{
\begin{tabular}{c|ccc|ccc|ccc|ccc}
\toprule
Methods & PSNR$\uparrow$ & SSIM$\uparrow$ & LPIPS$\downarrow$& PSNR$\uparrow$ & SSIM$\uparrow$ & LPIPS$\downarrow$& PSNR$\uparrow$ & SSIM$\uparrow$ & LPIPS$\downarrow$ & PSNR$\uparrow$ & SSIM$\uparrow$ & LPIPS$\downarrow$ \\
\midrule\midrule
ZipSplat~\cite{veicht2026zipsplat} & 20.54 & 0.563& 0.304& 19.38& 0.527& 0.358& 18.04& 0.500& 0.396& OOM& OOM& OOM\\
ZipSplat~\cite{veicht2026zipsplat}+Resplat~\cite{xu2026resplat} & 21.86& 0.632& 0.329& 20.08& 0.574& 0.393& OOM& OOM& OOM& OOM& OOM& OOM\\
\midrule
\textbf{\ours{} (Ours)} & \textbf{26.66}& \textbf{0.802}& \textbf{0.298}& \textbf{25.34}& \textbf{0.778}& \textbf{0.237}& \textbf{23.80}& \textbf{0.739}& \textbf{0.261}&  \textbf{24.37}& \textbf{0.731}& \textbf{0.272}\\
\bottomrule
\end{tabular}}
\end{table*}

\begin{table*}[!t]
\centering
\caption{\textbf{Computational cost.} Peak GPU memory, inference speed, and number of Gaussians on TartanAir dataset with varying numbers of input views.}
\label{tab:cost}
\vspace{-10pt}
\resizebox{\linewidth}{!}{
\begin{tabular}{l|ccc|ccc|ccc|ccc}
\toprule
\multirow{2}{*}{Methods} & \multicolumn{3}{c|}{128 views} & \multicolumn{3}{c|}{256 views} & \multicolumn{3}{c|}{512 views} & \multicolumn{3}{c}{1024 views} \\ 
& Mem. (GiB) & FPS & \#GS & Mem. (GiB) & FPS & \#GS & Mem. (GiB) & FPS & \#GS & Mem. (GiB) & FPS & \#GS \\
\midrule
\midrule
ZipSplat~\cite{veicht2026zipsplat} & 12.6 & 82.80& 1.33M& 18.0& 45.70& 2.65M& 28.8& 35.11& 5.31M& 50.4& 19.30& 10.62M\\
TokenGS~\cite{ren2026tokengs} & 8.0& 37.94& 0.26M& 14.3& 21.56& 0.26M& 26.9& 10.81& 0.26M& 52.2& 5.26& 0.26M\\
OF$^3$GS~\cite{chen2026freestreamgs} & 11.1& 4.98& 7.21M& 17.5& 3.67& 13.95M& 30.3& 2.32& 26.9M& OOM& OOM& OOM\\
S2Tok~\cite{li2026s2tok} & 7.4& 6.05& 0.08M& 9.5& 2.10& 0.10M& 9.6& 1.84& 0.13M& 9.7& 2.02& 0.13M\\
ReCoSplat~\cite{cheng2026recosplat} & 7.5& 60.81& 6.42M& 9.8& 58.06& 12.85M& 13.9& 53.97& 25.69M& 22.2& 47.31& 51.38M\\
tttLRM~\cite{wang2026tttlrm} & 10.3& 20.67& 11.2M& 15.0& 21.00& 22.5M& 24.2& 21.07& 45.0M& OOM& OOM& OOM\\
\midrule
\textbf{\ours{} w/o refiner (Ours)} & 9.8& 54.81& 0.81M& 12.0& 72.82& 1.40M& 18.1& 84.61& 2.82M& 34.9& 81.88& 5.99M\\
\textbf{\ours{} (Ours)} & 15.7& 26.76& 0.80M& 19.8& 24.37& 1.37M& 26.2& 20.28& 2.36M& 37.8& 15.97& 5.49M\\

\bottomrule
\end{tabular}}
\vspace{-10pt}
\end{table*}

\paragrapht{Per-Scene Optimization Baselines.}
We compare with GaME~\cite{yugay2026gaussian}, SplaTAM~\cite{keetha2024splatam}, and MonoGS~\cite{matsuki2024gaussian} using their official code, and render and evaluate their final Gaussians with the same pipeline as ours. All of them use the ground-truth poses. For SplaTAM, we enable its ground-truth pose option, and for MonoGS, which has no such option, we replace tracking with the ground-truth cameras and set the learning rate of the camera parameters to zero. The RGB-D methods take the shared DA3 depth in place of sensor depth. Since the DA3 depth is noisier than sensor depth, we adjust the change detection thresholds of GaME and the scene scale of SplaTAM and MonoGS, and all such choices are made using the input views of a single scene (cone, Day 0) and never the test views. For CL-Splats, we initialize Day 0 with the COLMAP points observed in Day 0 and keep the official 100 iterations for Day 1, as more iterations degraded the results. Since these methods optimize each scene with ground-truth poses and depth, they serve as a reference rather than a direct counterpart of feed-forward methods.
\section{Additional Analysis}
\label{sec:add_analysis}

\begin{figure}[t]
    \centering
    \includegraphics[width=\linewidth]{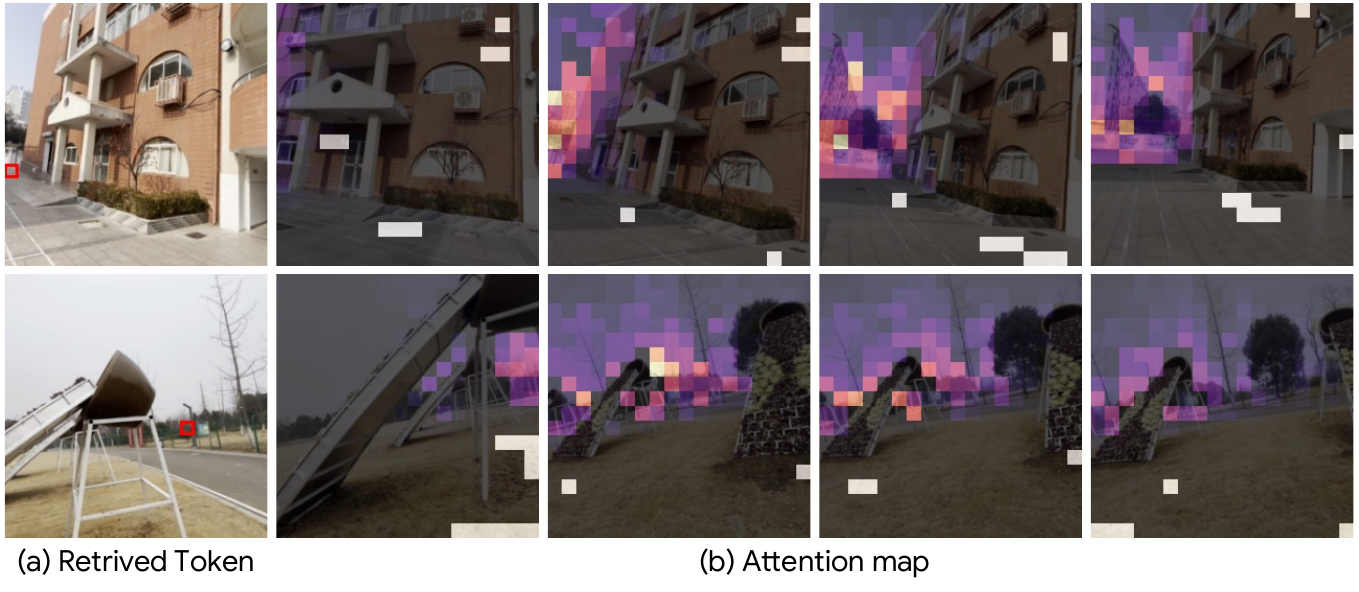}
    \vspace{-20pt}
    \caption{\textbf{Analysis of token memory retrieval.}}
    \label{fig:retrieval_vis}
\end{figure}
\begin{table}[!t]
\centering
\caption{\textbf{Robustness to chunk size.}}
\label{tab:supp_chunk}
\vspace{-10pt}
\resizebox{0.7\linewidth}{!}{
\begin{tabular}{c|ccc}
\toprule
\# of chunks & PSNR$\uparrow$ & SSIM$\uparrow$ & LPIPS$\downarrow$ \\
\midrule\midrule
12& 23.64& 0.704& 0.305\\
18& 24.12& 0.723& 0.283\\
\textbf{24}& 24.37& \textbf{0.731}& 0.272\\
30 & \textbf{24.41}& 0.730& \textbf{0.269}\\
36& 24.20& 0.722& 0.272\\
42& 24.10& 0.718& 0.273\\
48& 23.99& 0.711& 0.275\\
\bottomrule
\end{tabular}}
\end{table}

\subsection{Comparison with Offline Refinement}
A natural alternative to our streaming token refiner is to refine the output of an offline model. We therefore apply ReSplat~\cite{xu2026resplat} to the Gaussians predicted by ZipSplat~\cite{veicht2026zipsplat} from all input views, and report the results on TartanAir in Tab.~\ref{tab:zip_resplat}. This combination brings only a marginal gain in NVS performance, and runs out of memory from 512 input views. We attribute this to two limitations. First, since the refinement is applied after the offline reconstruction, all Gaussians of the scene must be refined at once. The refiner then has to handle too much information jointly, which makes it difficult to identify and correct individual errors, and its memory grows with the entire scene, quickly exceeding the GPU capacity. Second, ZipSplat must process all images at once, and its initial reconstruction already degrades on long sequences. Refining such a poor initialization yields limited improvement, since many errors, such as missing or misplaced regions, cannot be corrected by residual updates alone. In contrast, \ours{} refines only the Gaussians affected by each new chunk while the scene is built incrementally, so the refinement starts from a reliable reconstruction and avoids processing the entire scene at once.

\subsection{Computational Cost}
Tab.~\ref{tab:cost} compares the computational cost of \ours{} with the baselines on TartanAir with 128 to 1024 input views, measured on a single NVIDIA H100 GPU. Offline methods process all views at once, so their speed drops and their memory grows rapidly with the number of views, and some streaming baselines also run out of memory at 1024 views. In contrast, the speed of \ours{} without the refiner does not decrease as the sequence grows, making it the fastest among all methods from 256 views. Its memory still increases with the sequence length, as the Gaussians and tokens of all previous chunks are stored. Since the 3D Gaussian spatial memory avoids redundant Gaussians, however, this growth follows the size of the reconstructed scene rather than the number of input views, and remains much slower than that of the offline methods. \ours{} also uses about half as many Gaussians as ZipSplat at every length, and fewer than all baselines except S2Tok and TokenGS, which keep a fixed budget of Gaussians. Adding the refiner lowers the speed and raises the memory usage, but \ours{} still processes a chunk of 24 views in about one to one and a half seconds, its memory remains below that of the offline methods at 1024 views, and it even reduces the number of Gaussians by suppressing outdated ones. Since the variant without the refiner already remains competitive with the baselines (Tab.~\textcolor{cvprblue}{4}), it can serve as a reasonable option when speed is a priority.

\subsection{Analysis of Token Retrieval}
To examine how the token memory retrieval works in practice, we visualize a retrieved token in Fig.~\ref{fig:retrieval_vis}. For chunk $n$, we select one of the retrieved tokens and mark the region of the previous chunk from which it originates (a). We then visualize the attention of this token over the images of chunk $n$ (b). The token attends strongly to the regions of the current images that correspond to its origin, while its attention remains low in images where no such region is visible. This suggests that the decoder brings in information about the same region from previous chunks and reuses it when reconstructing the current chunk, which supports our claim that the token memory retrieval helps recover poorly reconstructed regions.

\subsection{Chunk Size}
We analyze how the number of images per chunk $S$ affects the reconstruction quality. We vary $S$ from 12 to 48 on TartanAir, using the full sequences as input, while keeping the total number of input views fixed. As shown in Tab.~\ref{tab:supp_chunk}, \ours{} achieves consistent performance across all chunk sizes. Smaller chunks increase the number of chunks to be merged, which makes the reconstruction more prone to redundancy and interference, while larger chunks provide more views per chunk but process fewer chunks. \ours{} remains stable in both regimes, since the 3D Gaussian spatial memory prevents redundant Gaussians regardless of how often new chunks arrive, and the streaming token refiner corrects interference whenever a new chunk is merged. We attribute this robustness also to our training strategy, which splits each training sample into chunks of randomly chosen sizes between 6 and 24 images, so that the model does not depend on a specific chunk size. Notably, \ours{} also generalizes to a chunk size of 48, which exceeds the range seen during training.

\clearpage
\section{Additional Ablation Studies}
\label{sec:add_ablation}
\begin{table}[t]
\centering
\caption{\textbf{Ablation on the coverage map of the 3D Gaussian spatial memory.}}
\label{tab:supp_abl_mask}
\vspace{-10pt}
\resizebox{0.8\linewidth}{!}{
\begin{tabular}{l|ccc}
\toprule
Coverage & PSNR$\uparrow$ & SSIM$\uparrow$ & LPIPS$\downarrow$ \\
\midrule\midrule
Opacity only & 21.31& 0.636& 0.334\\
RGB error only & 21.42& 0.646& 0.313\\
Hard mask & 21.44& 0.649& 0.307\\
\midrule
\textbf{\ours{} (Ours)} & \textbf{21.87}& \textbf{0.659}& \textbf{0.290}\\
\bottomrule
\end{tabular}}
\end{table}
\begin{table}[t]
\centering
\caption{\textbf{Ablation on loss terms.}}
\label{tab:supp_abl_loss}
\vspace{-10pt}
\resizebox{0.7\linewidth}{!}{
\begin{tabular}{cc|ccc}
\toprule
$\mathcal{L}_\mathrm{new}$ & $\mathcal{L}_\mathrm{reg}$ & PSNR$\uparrow$ & SSIM$\uparrow$ & LPIPS$\downarrow$ \\
\midrule\midrule
\ding{55} & \ding{55} & 21.48& 0.646& 0.310\\
\ding{55} & \ding{51} & 21.73& 0.647& 0.303\\
\ding{51} & \ding{55} & 21.35& 0.643& 0.314\\
\midrule
\ding{51} & \ding{51} & \textbf{21.87}& \textbf{0.659}& \textbf{0.290}\\
\bottomrule
\end{tabular}}
\end{table}
\begin{table}[t]
\centering
\caption{\textbf{Ablation on the token memory retrieval.}}
\label{tab:supp_abl_retrieval}
\vspace{-10pt}
\resizebox{0.8\linewidth}{!}{
\begin{tabular}{l|ccc}
\toprule
Token Memory Retrieval & PSNR$\uparrow$ & SSIM$\uparrow$ & LPIPS$\downarrow$ \\
\midrule\midrule
None & 21.56 & 0.645 & 0.322 \\
Random Select & 21.57 & 0.645 & 0.321 \\
\midrule
\textbf{\ours{} (Ours)} & \textbf{21.87}& \textbf{0.659}& \textbf{0.290}\\
\bottomrule
\end{tabular}}
\end{table}
\begin{table}[t]
\centering
\caption{\textbf{Ablation on the streaming token refiner.}}
\label{tab:supp_abl_refiner}
\vspace{-10pt}
\resizebox{\linewidth}{!}{
\begin{tabular}{cccc|ccc}
\toprule
Token Retrieval & Refine target & Type Emb. & Prev. Error map & PSNR$\uparrow$ & SSIM$\uparrow$ & LPIPS$\downarrow$ \\
\midrule\midrule
\ding{55} & Token & \ding{51} & \ding{51} & OOM & OOM & OOM \\
\midrule
\ding{51} & Gaussian & \ding{51} & \ding{51} & 24.75& 0.752& 0.262\\
\ding{51} & Token & \ding{55} & \ding{51} & 24.85& 0.740& 0.257\\
\ding{51} & Token & \ding{51} & \ding{55} & 25.00& 0.766& 0.260\\

\midrule
\ding{51} & Token & \ding{51}& \ding{51}&  \textbf{25.34}& \textbf{0.778}& \textbf{0.237}\\
\bottomrule
\end{tabular}}
\end{table}

\subsection{Ablation Studies on the 3D Gaussian Spatial Memory}
\paragrapht{Coverage Map.}
We analyze how the coverage map of the 3D Gaussian spatial memory is constructed. All variants are trained for 20K steps and evaluated on TartanAir~\cite{wang2020tartanair} with 256 input views. We compare our design, in which $\mathcal{P}_{\mathrm{cov}}$ learns a soft coverage from both the error map and the rendered opacity, with three alternatives. \emph{Opacity only} predicts the coverage from the rendered opacity alone, and \emph{RGB error only} predicts it from the error map alone. \emph{Hard mask} binarizes both cues with fixed thresholds and restricts k-means to the features inside the resulting mask, without any learned weighting.

As shown in Tab.~\ref{tab:supp_abl_mask}, using the opacity alone fails in regions that are covered by existing Gaussians but poorly reconstructed. Since such regions already have high opacity, they are regarded as reconstructed, and no new queries are assigned to correct them. Using the RGB error alone fails in the opposite way. Pixels that no Gaussian covers are rendered as the black background, so in dark regions the error stays small even when nothing has been reconstructed, and these regions are wrongly treated as covered. The error is also sensitive to view-dependent appearance and exposure changes, which spuriously triggers new queries in regions that are already reconstructed. Combining the two cues resolves both failure cases, as the opacity reveals uncovered regions regardless of their brightness and the error reveals covered but inaccurate regions. Finally, the hard mask depends on heuristic thresholds and makes a binary decision for every feature, so it cannot express partially reconstructed regions and is sensitive to the threshold values. Learning a soft coverage with $\mathcal{P}_{\mathrm{cov}}$ instead lets the model decide where to generate Gaussians, yielding the best performance.

\paragrapht{Loss Terms.}
We also evaluate the losses on the new Gaussians, $\mathcal{L}_\mathrm{new}$ and $\mathcal{L}_\mathrm{reg}$, under the same setting by removing each of them and both together (Tab.~\ref{tab:supp_abl_loss}). Without $\mathcal{L}_\mathrm{new}$, the new Gaussians are supervised only through the merged scene by $\mathcal{L}_\mathrm{photo}$, and nothing restricts them to the regions that the previous scene fails to explain. As a result, Gaussians are generated over the entire view, which greatly increases their number and produces redundant Gaussians that overlap the existing reconstruction and cause artifacts. Removing $\mathcal{L}_\mathrm{reg}$ also degrades the results, yielding the lowest PSNR among all variants. While $\mathcal{L}_\mathrm{new}$ focuses the new Gaussians on uncovered or inaccurate regions, $\mathcal{L}_\mathrm{reg}$ explicitly suppresses their opacity in reconstructed regions, which is critical for avoiding redundant Gaussians. The full model achieves the best results only with both losses, confirming their complementary roles, with $\mathcal{L}_\mathrm{new}$ guiding where the new Gaussians should be generated and $\mathcal{L}_\mathrm{reg}$ suppressing them elsewhere.

\subsection{Ablation Studies on the Token Memory Retrieval}
We examine how tokens are retrieved from the token memory retrieval under the same setting. We compare the token memory retrieval, which selects the top-$R$ tokens by their visibility in the current views, with retrieving $R$ tokens at random and with using no retrieved tokens. As shown in Tab.~\ref{tab:supp_abl_retrieval}, random retrieval brings no improvement over using no retrieved tokens, whereas the token memory retrieval improves all metrics. Since the scene grows over a long sequence, most randomly retrieved tokens describe regions far from the current views and thus provide little useful information to the decoder. In contrast, the token memory retrieval provides only the tokens that overlap the current views, which lets the decoder reuse what previous chunks have observed in the same regions.

\subsection{Ablation Studies on the Streaming Token Refiner}
Tab.~\ref{tab:supp_abl_refiner} analyzes the design of the streaming token refiner on TartanAir with 256 input views. Without retrieving the existing tokens from the token memory retrieval, the refiner must process all accumulated tokens, whose number grows with the stream length, and runs out of memory. Retrieving only the tokens that contribute to the current views is therefore essential in the streaming setting.

Refining the Gaussian parameters directly instead of the tokens performs the worst among the remaining variants. Updating a token moves all of its $M$ Gaussians coherently through the decoder head $\mathcal{H}$, which keeps the learned structure within each cluster, whereas updating each Gaussian independently can break this structure. Refining tokens also reduces the number of elements by a factor of $M$, so each local attention covers a wider region of the scene.

Removing the type embeddings degrades all metrics, with the largest drop in SSIM. Without them, the refiner cannot tell which tokens were newly generated, and thus cannot attribute the degradation of previous views to the new Gaussians. Finally, removing $\mathbf{E}^u_{\text{prev}}$, the error map without the new Gaussians, also degrades the results, particularly in LPIPS. Given only $\mathbf{E}^u_{\text{cur}}$, the refiner cannot distinguish errors introduced by the new Gaussians from those already present, which confirms that comparing the two error maps reveals how the new Gaussians affect the existing reconstruction.

\clearpage
\section{Additional Qualitative Results}
\label{sec:add_qual}
\begin{figure*}[!t]
    \centering
    \includegraphics[width=0.75\linewidth]{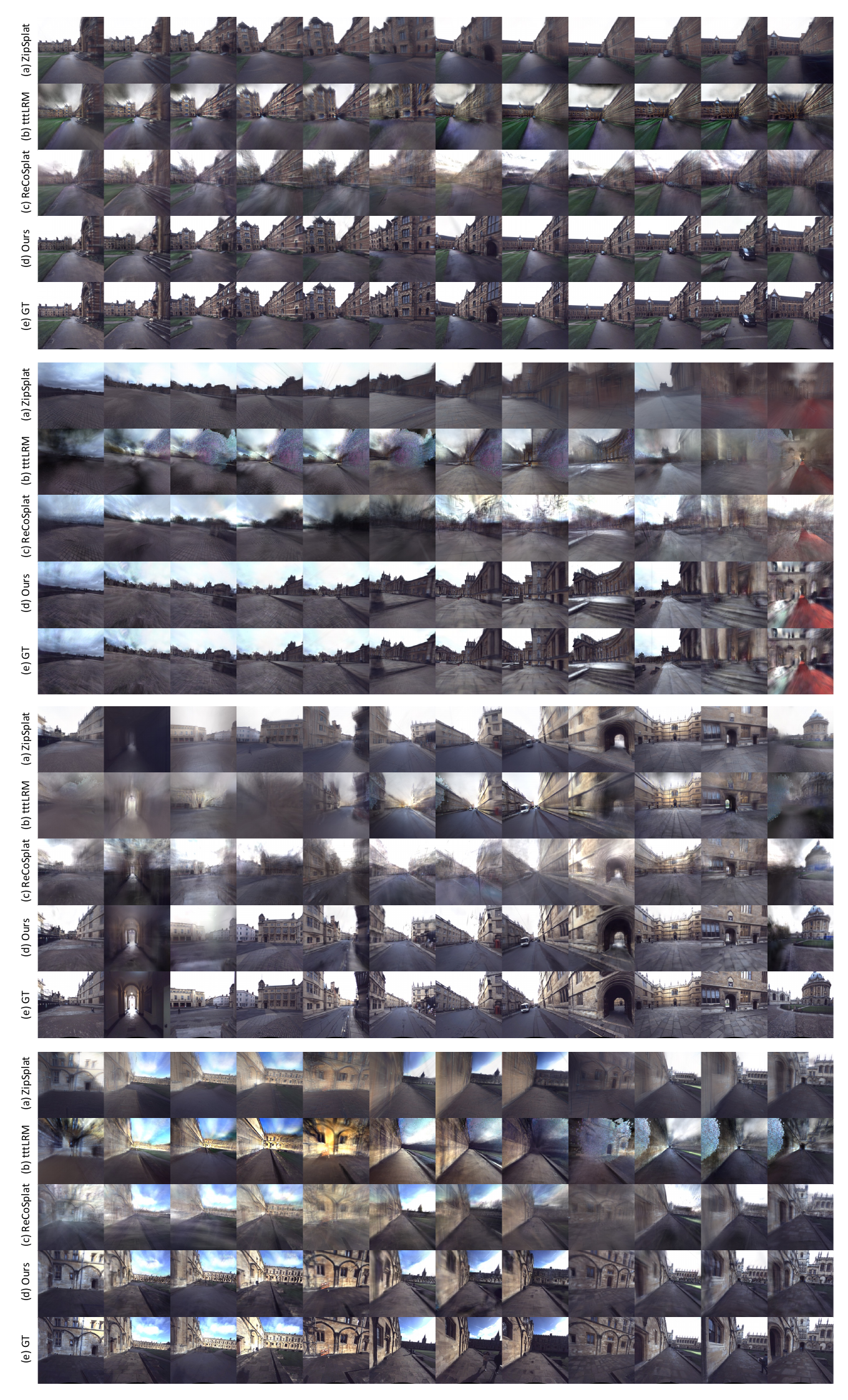}
    \vspace{-10pt}
    \caption{\textbf{Qualitative results of novel view synthesis on the short sequences.}}
    \label{fig:supple_qual_1}
    \vspace{-10pt}
\end{figure*}

\begin{figure*}[!t]
    \centering
    \includegraphics[width=0.75\linewidth]{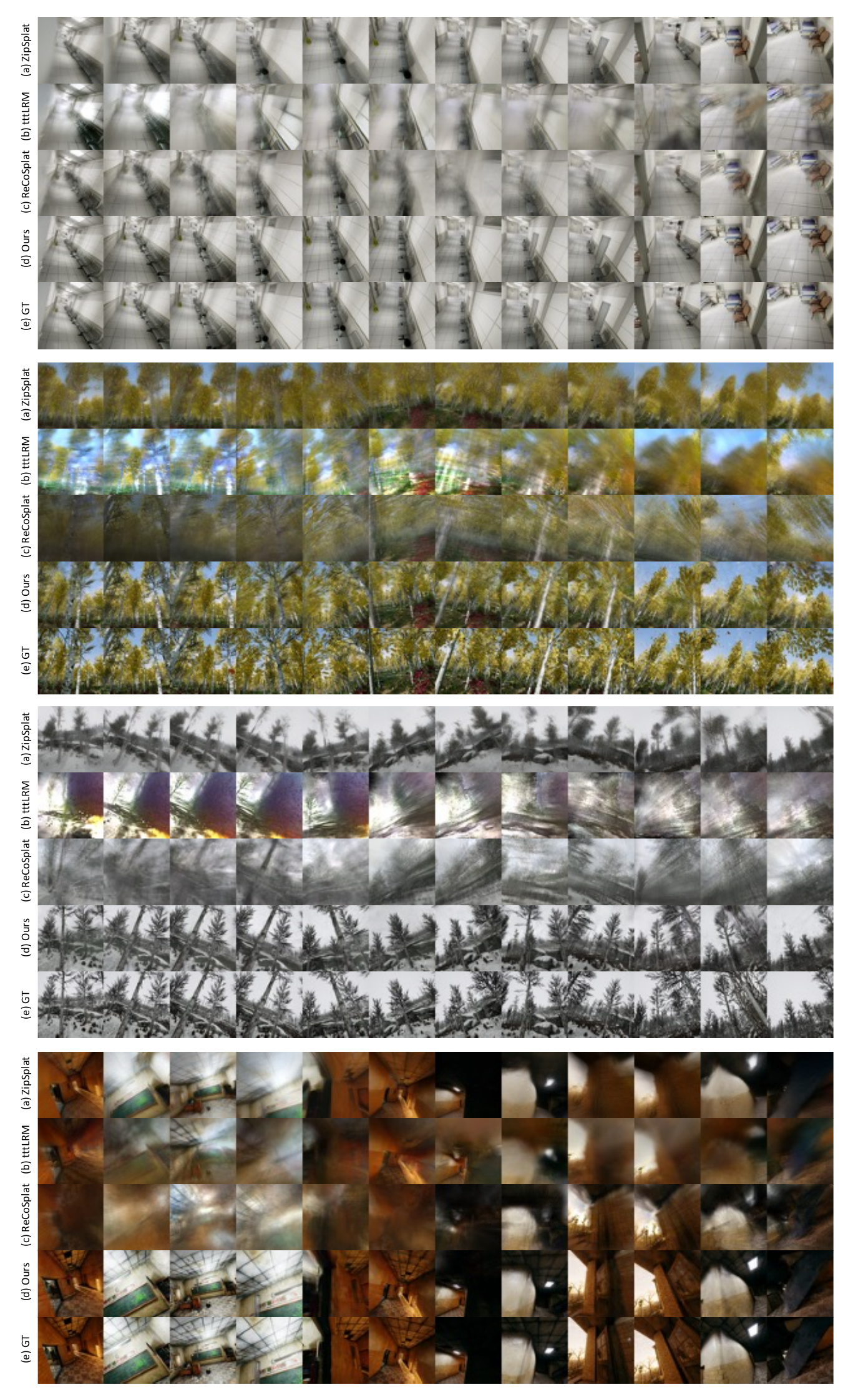}
    \vspace{-10pt}
    \caption{\textbf{Qualitative results of novel view synthesis on the short sequences.}}
    \label{fig:supple_qual_2}
    \vspace{-10pt}
\end{figure*}

\begin{figure*}[!t]
    \centering
    \includegraphics[width=0.75\linewidth]{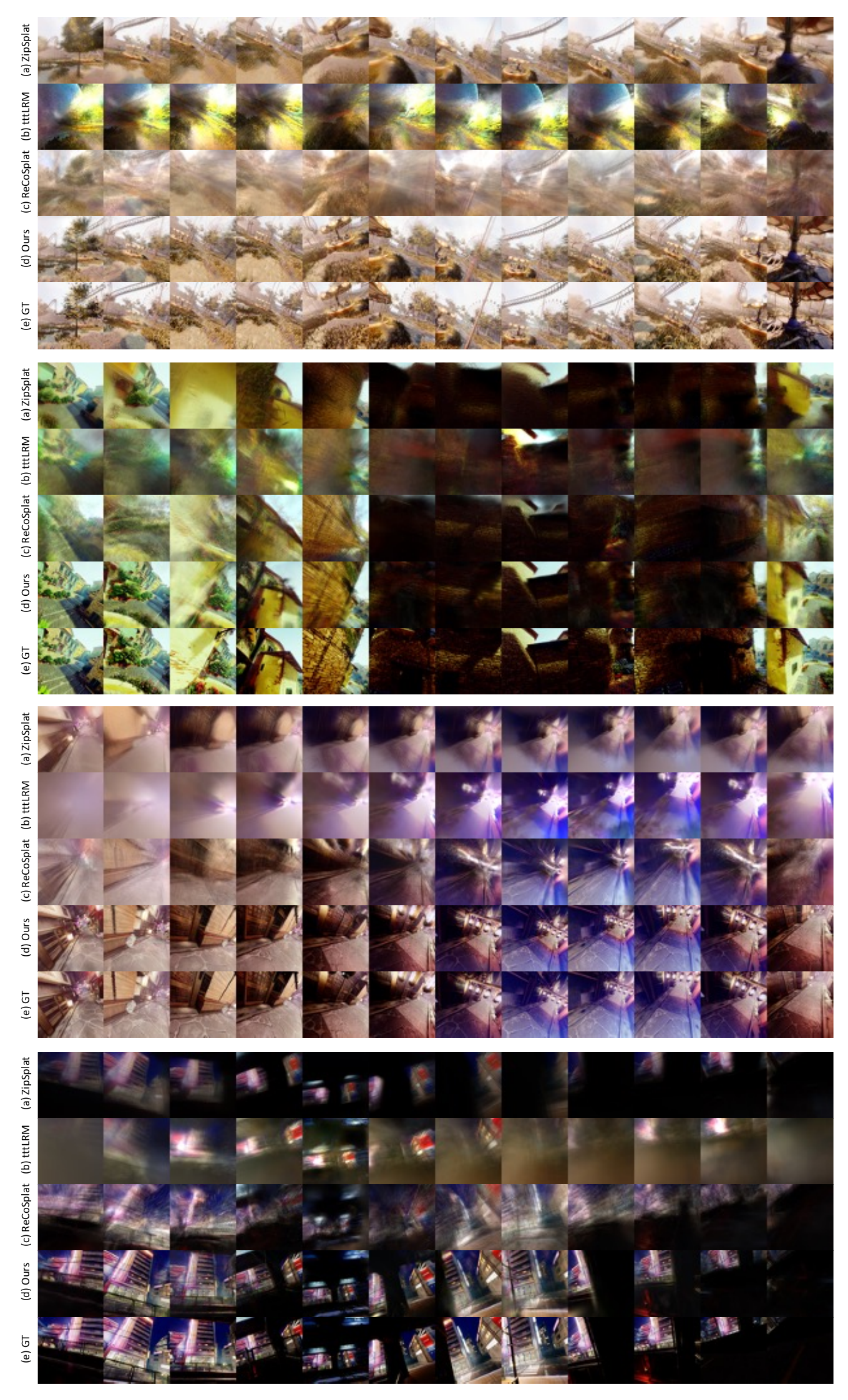}
    \vspace{-10pt}
    \caption{\textbf{Qualitative results of novel view synthesis on the short sequences.}}
    \label{fig:supple_qual_3}
    \vspace{-10pt}
\end{figure*}

\begin{figure*}[!t]
    \centering
    \includegraphics[width=0.75\linewidth]{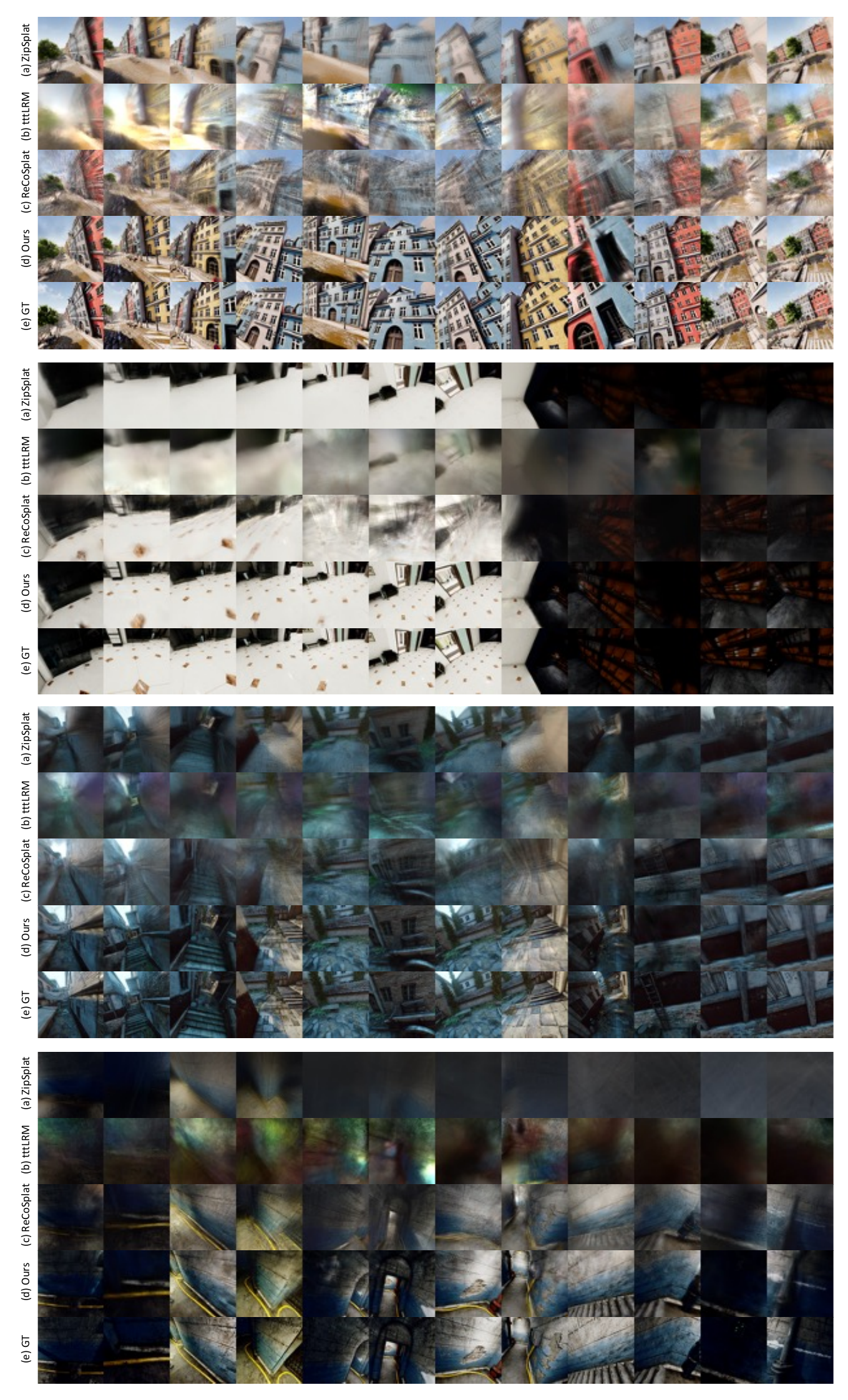}
    \vspace{-10pt}
    \caption{\textbf{Qualitative results of novel view synthesis on the short sequences.}}
    \label{fig:supple_qual_4}
    \vspace{-10pt}
\end{figure*}

\begin{figure*}[!t]
    \centering
    \includegraphics[width=0.75\linewidth]{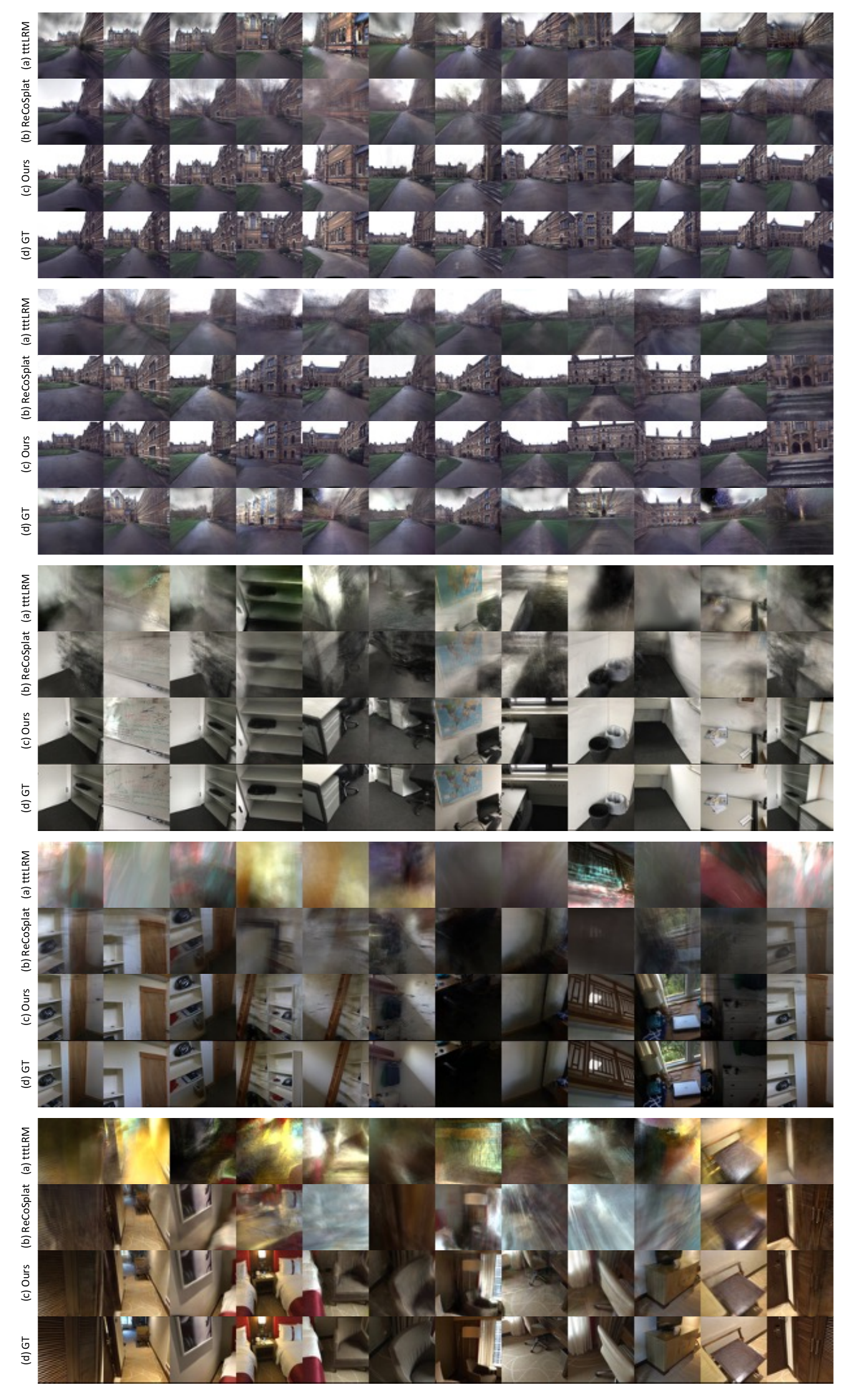}
    \vspace{-10pt}
    \caption{\textbf{Qualitative results of novel view synthesis on the long sequences.}}
    \label{fig:supple_qual_long_1}
    \vspace{-10pt}
\end{figure*}

\begin{figure*}[!t]
    \centering
    \includegraphics[width=0.75\linewidth]{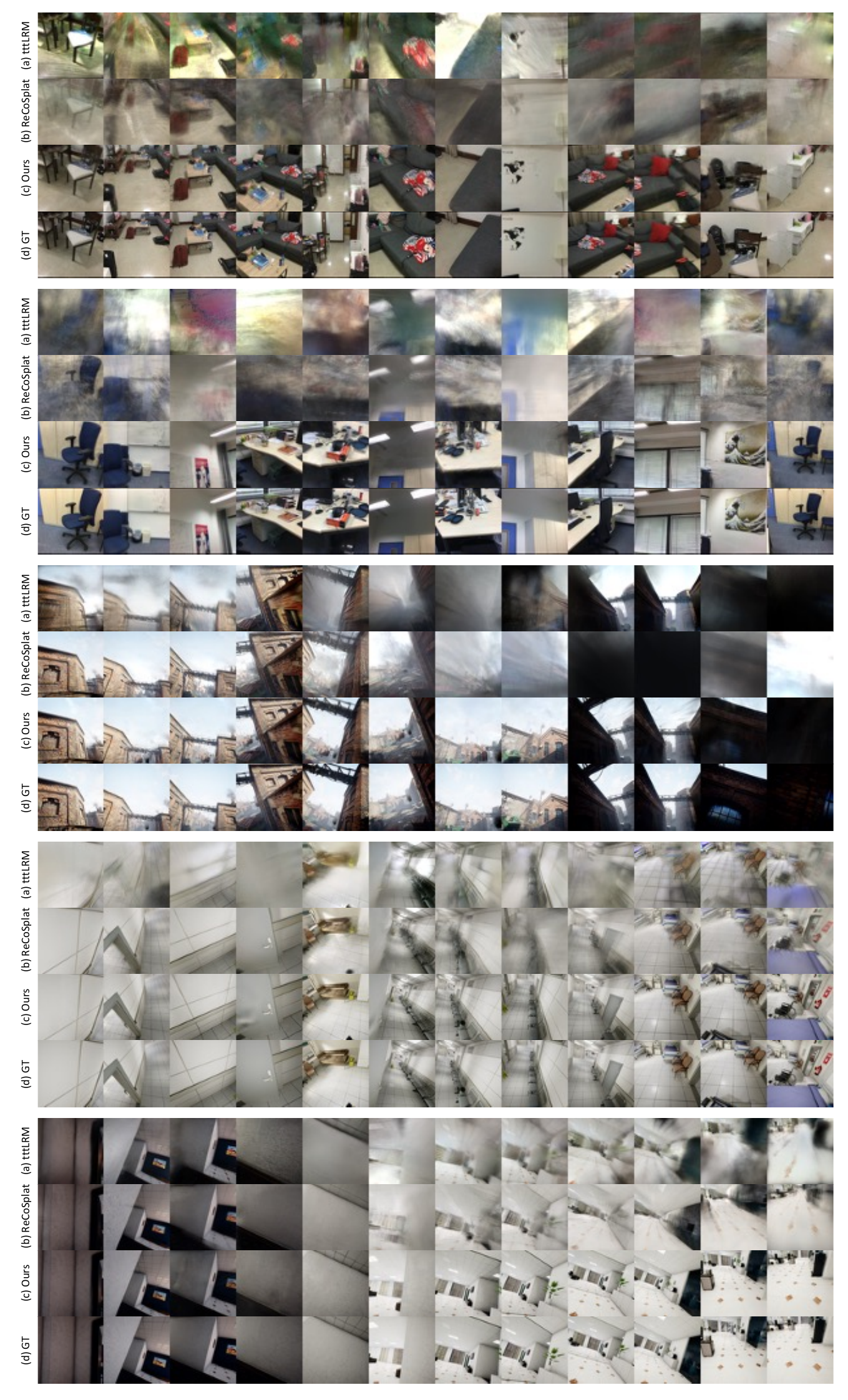}
    \vspace{-10pt}
    \caption{\textbf{Qualitative results of novel view synthesis on the long sequences.}}
    \label{fig:supple_qual_long_2}
    \vspace{-10pt}
\end{figure*}

\begin{figure*}[!t]
    \centering
    \includegraphics[width=0.75\linewidth]{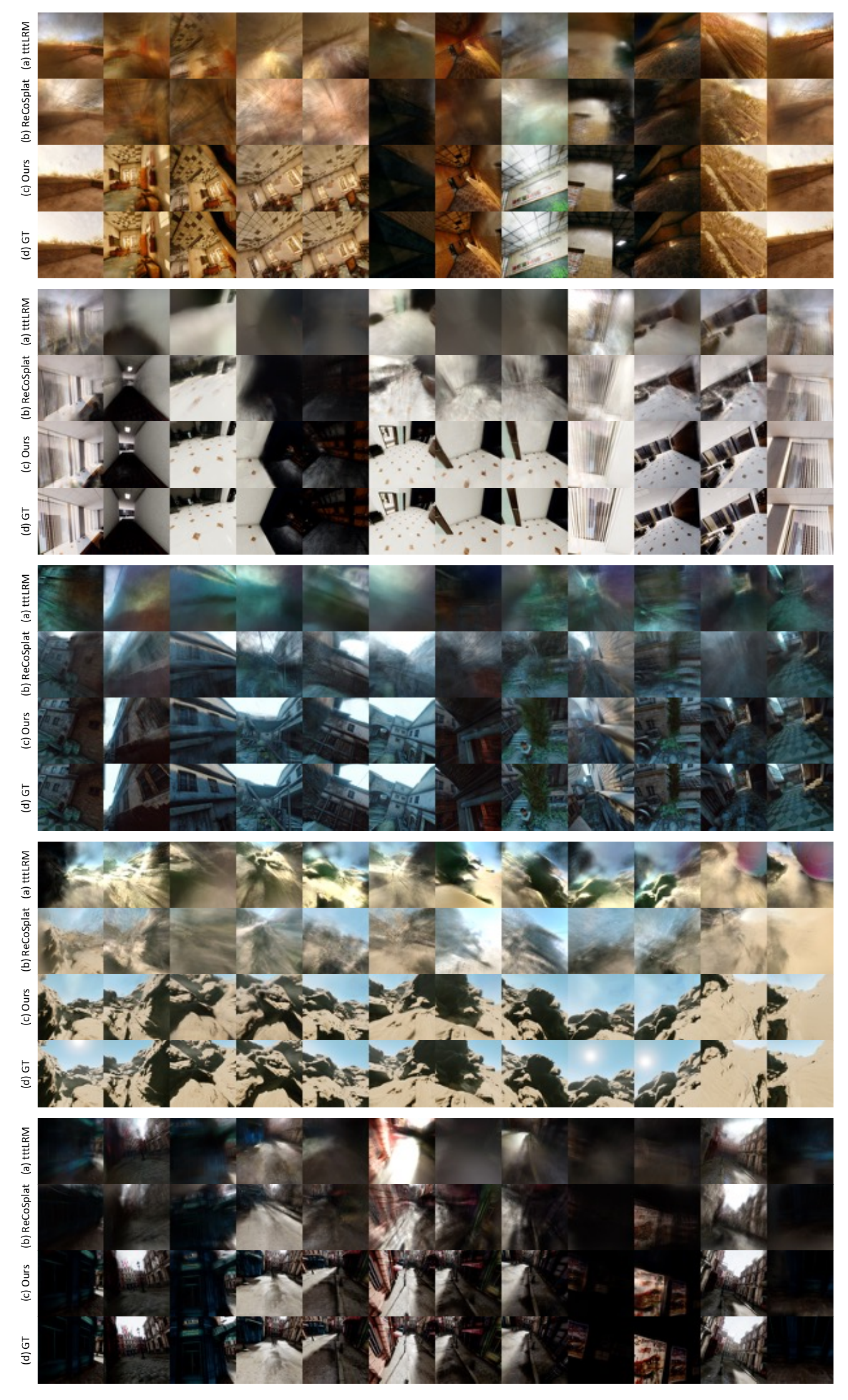}
    \vspace{-10pt}
    \caption{\textbf{Qualitative results of novel view synthesis on the long sequences.}}
    \label{fig:supple_qual_long_3}
    \vspace{-10pt}
\end{figure*}

We provide additional qualitative results in Fig.~\ref{fig:supple_qual_1}, Fig.~\ref{fig:supple_qual_2}, Fig.~\ref{fig:supple_qual_3}, Fig.~\ref{fig:supple_qual_4}, Fig.~\ref{fig:supple_qual_long_1}, Fig.~\ref{fig:supple_qual_long_2}, and Fig.~\ref{fig:supple_qual_long_3}. Fig.~\ref{fig:supple_qual_1}, Fig.~\ref{fig:supple_qual_2}, Fig.~\ref{fig:supple_qual_3}, and Fig.~\ref{fig:supple_qual_4} compare \ours{} with the baselines on short sequences, where offline methods can still process all input views. Fig.~\ref{fig:supple_qual_long_1}, Fig.~\ref{fig:supple_qual_long_2}, and Fig.~\ref{fig:supple_qual_long_3} show the results of \ours{} on full sequences, where offline methods run out of memory. We also provide video results in the supplementary video.

\section{Limitation}
\label{sec:limitation}
While \ours{} handles scene changes between captures, such as objects that are removed, added, or moved between Day 0 and Day 1 in the continual setting, it does not yet support dynamic scenes in which objects move continuously within the stream. Our formulation assumes that the scene is static while each chunk is captured, and the Gaussians carry no notion of time. As a result, a moving object observed across consecutive chunks may be regarded as a change to be refined at every chunk, leaving traces of its past positions or being blurred out instead of being tracked. Extending \ours{} to dynamic scenes, for example by equipping each Gaussian token with temporal attributes and supervising its motion across chunks, is a promising direction for future work.


\end{document}